\documentclass{article}

\usepackage{arxiv}

\usepackage[utf8]{inputenc}
\usepackage[T1]{fontenc}
\usepackage{microtype}
\usepackage{textcomp}

\usepackage{amsmath,amssymb,amsthm}
\usepackage{mathtools}
\usepackage{bm}

\usepackage{algorithm}
\usepackage{algpseudocode}

\usepackage[table]{xcolor}
\usepackage{graphicx}
\usepackage{tikz}
\usetikzlibrary{
    shapes,
    arrows,
    positioning,
    calc,
    fit,
    backgrounds,
    decorations.pathreplacing
}
\usepackage{pgfplots}
\pgfplotsset{compat=1.18}
\usepackage[
    caption=false,
    font=normalsize,
    labelfont=sf,
    textfont=sf
]{subfig}

\usepackage{array}
\usepackage{booktabs}
\usepackage{tabularx}
\usepackage{multirow}
\usepackage{threeparttable}
\usepackage{makecell}

\usepackage[numbers,sort&compress]{natbib}
\usepackage[hidelinks]{hyperref}
\usepackage{orcidlink}
\usepackage{cleveref}
\hypersetup{
    pdftitle={ADAPT: Change-Point-Aware Client Selection for Byzantine Federated Learning under Non-Stationary Adversaries},
    pdfauthor={Biniyam Deressa and M. Anwar Hasan}
}
\newcommand{\ADAPTcode}{%
  \href{https://github.com/BiniyamDeressa/ADAPT}%
  {\textcolor{blue}{ADAPT source code}}%
}

\makeatletter
\def\theHALG@line{\thealgorithm.\arabic{ALG@line}}
\makeatother

\usepackage{enumitem}

\newcommand{\norm}[1]{\left\lVert #1 \right\rVert}

\theoremstyle{plain}
\newtheorem{theorem}{Theorem}[section]
\newtheorem{lemma}[theorem]{Lemma}
\newtheorem{corollary}[theorem]{Corollary}
\newtheorem{proposition}[theorem]{Proposition}

\theoremstyle{definition}
\newtheorem{definition}{Definition}[section]
\newtheorem{assumption}{Assumption}[section]
\newtheorem{remark}{Remark}[section]

\crefname{theorem}{Theorem}{Theorems}
\crefname{lemma}{Lemma}{Lemmas}
\crefname{corollary}{Corollary}{Corollaries}
\crefname{proposition}{Proposition}{Propositions}
\crefname{definition}{Definition}{Definitions}
\crefname{assumption}{Assumption}{Assumptions}
\crefname{remark}{Remark}{Remarks}
\crefname{section}{Section}{Sections}
\crefname{table}{Table}{Tables}
\crefname{equation}{Eq.}{Eqs.}

\renewcommand{\shorttitle}{\small\bfseries ADAPT: Change-Point-Aware Client Selection for Byzantine Federated Learning}

\title{
    \textbf{
        ADAPT: Change-Point-Aware Client Selection
        for Byzantine Federated Learning
        under Non-Stationary Adversaries
    }
}

\author{
    Biniyam Deressa \\
    {\small Department of Electrical and Computer Engineering} \\
    {\small University of Waterloo} \\
    {\small Waterloo, ON N2L 3G1, Canada} \\
    {\small \texttt{bderessa@uwaterloo.ca}}
    \And
    M. Anwar Hasan \\
    {\small Department of Electrical and Computer Engineering} \\
    {\small University of Waterloo} \\
    {\small Waterloo, ON N2L 3G1, Canada} \\
    {\small \texttt{ahasan@uwaterloo.ca}}
}

\date{}

\AtBeginDocument{%
    
}

\begin{document}

\maketitle

\begin{abstract}
Reputation-based client selection can delay detection of changes in
clients that a federated learning server rarely queries. We quantify
how this feedback constraint affects detection and Byzantine
participation. When a change affects only a subset of clients and the
conditional feedback laws elsewhere remain unchanged, detection
probability is at most the false-alarm probability plus the probability
of querying at least one affected client.
We analyze \textbf{ADAPT-M}, a monitoring-based extension that draws a
fresh uniform sample each round and restarts exponential weights on an
alarm. Under separated variance signatures, sufficiently long regimes and
a conditional score margin $\Delta>0$, the expected number of Byzantine
selections per slot over $T$ rounds is
$O\!\left(\Delta^{-1}\sqrt{(K+1)TN\ln N/m_{\mathrm{mon}}}+KD\right)$.
Here $K$ bounds the number of changes, $N$ is the client population,
$m_{\mathrm{mon}}$ is the monitoring sample size and $D$ bounds detection
delay. The proof allows the highest-scoring honest client to change every
round. We also bound switching score regret and derive a lower bound
that accounts for all queried scores. \textbf{ADAPT-R} combines stored
reputations, hierarchical selection and selective restart without
requesting updates outside the selected cohort. We bound the effect
of stale reputations on its alarm decisions and evaluate ADAPT-R on CIFAR-10
and a 62-class handwritten character classification task. On CIFAR-10,
ADAPT-R and FLTrust both use labeled reference examples from the
evaluation split. Across three target attack schedules of 100 rounds
each, ADAPT-R's reported mean final accuracy exceeded FLTrust's by
2.76--5.22 percentage points.
\end{abstract}

\section{Introduction}

Federated learning (FL) allows clients to train a shared model while
keeping their raw data local. Applications include healthcare, finance
and mobile devices~\cite{mcmahan2017communication,kairouz2021advances,rieke2020future,hard2018federated}.
Because the server cannot inspect local data or training, FL is exposed to
\emph{Byzantine} participants that submit crafted updates to degrade accuracy,
prevent convergence, or implant
backdoors~\cite{blanchard2017machine,yin2018byzantine,fang2020local,bagdasaryan2020backdoor}.
Krum, coordinate-wise median and trimmed mean limit the influence of
adversarial updates under assumptions on their number and the distribution
of honest updates~\cite{blanchard2017machine,yin2018byzantine}.
FLTrust instead uses a trusted reference update to normalize and weight
client contributions~\cite{cao2020fltrust}. Client selection acts earlier
in the round by controlling which clients can contribute
updates~\cite{deressa2024trustbandit,wan2022shielding}.

\subsection{Temporal Non-Stationarity as a Security Threat}

A defense calibrated to a fixed adversary fraction may respond slowly
when compromised clients coordinate their attacks, suspend them, or
build a favorable reputation before attacking. Stored reputations can
then reflect the preceding regime. Detecting the transition requires
observations of current client behavior.

Prior work on dynamic FL addresses client selection with change
detection and restarts~\cite{li2026flex}, participation-aware Byzantine
defenses~\cite{wen2026rethinking}, and Byzantine-robust online optimization
with dynamic regret~\cite{tian2026dynamic}. We ask how often a server
selects active attackers when both the attacking set and the ranking
of honest clients change. A selector can match the best fixed honest
client's score while repeatedly selecting attackers. We therefore
analyze Byzantine participation directly and characterize the
observations needed to detect changes in the active set.

\subsection{Contributions}

ADAPT-R selects clients from stored reputation histories. In ADAPT-M,
every client has the same probability of entering the monitoring sample,
regardless of its probability of selection for aggregation.

\begin{enumerate}[leftmargin=*, nosep]
\item \textbf{Reputation-based selection and empirical evaluation.}
ADAPT-R uses stored reputations to select clients and current alignment
scores to aggregate their updates. A change detector triggers selective
restart (Section~\ref{sec:practical}). We evaluate accuracy across attack
schedules, reference-set sizes, component ablations and attack families,
and measure the total time per simulated round (Section~\ref{sec:experiments}).

\item \textbf{Necessity and observability.}
Unrestricted changes in the attacking set can force the expected number
of Byzantine selections to grow linearly with the horizon
(Proposition~\ref{prop:necessity}). Under partial observation, a
two-world coupling bounds detection power by false-alarm probability plus the
probability of querying a changed client (Theorem~\ref{thm:coverage}). Fresh
coverage is necessary for power above the false-alarm rate in this setting.
We also bound the effect of stale scores on ADAPT-R's alarm decisions
(Proposition~\ref{prop:alarm_stability}).

\item \textbf{Detection and signature-preserving attacks.}
We derive the fresh-score variance signature, including cross-client
covariance (Lemma~\ref{lem:signature}), and separate an attack's mean alignment
deficit from changes in honest dispersion
(Proposition~\ref{prop:confinement}). A uniform concentration event gives
false-alarm and delay guarantees for sufficiently long, separated regimes
(Lemma~\ref{lem:detection}).

\item \textbf{Byzantine participation.}
We compare ADAPT-M's selection distribution with its restriction to the
honest clients. This comparison bounds expected Byzantine selections
under a conditional score margin, even when the ranking of honest
clients changes within a regime (Theorem~\ref{thm:direct_participation}).
Proposition~\ref{cor:contamination} identifies the additional term
needed to bound participation using fixed-client regret.

\item \textbf{Switching regret and training progress.}
A stopped-prefix analysis covers predictable comparators and random restart
times (Lemma~\ref{lem:stopped_ew}, Theorem~\ref{thm:upper_bound}).
A fixed-instance lower bound counts all observed scores, including cohort
feedback (Theorem~\ref{thm:lower_bound}). For comparable monitoring and
cohort budgets and controlled delay cost, the exploration rates agree
within $O(\sqrt{\ln N})$ (Corollary~\ref{cor:near_optimal}).
Proposition~\ref{prop:descent} gives a conditional one-step descent bound
for the shared aggregate. Lemma~\ref{lem:discount} and
Proposition~\ref{prop:stored_monitor} quantify the effects of smoothing
and stale observations in ADAPT-R.
\end{enumerate}

The empirical and theoretical results address different observation
budgets. ADAPT-R requests only the selected updates. ADAPT-M can query
additional clients and resets the entire selector after an alarm.
Sections~\ref{sec:practical} and~\ref{sec:method} specify these procedures,
Section~\ref{sec:theory} gives the analysis, and
Section~\ref{sec:experiments} evaluates ADAPT-R under the reference-overlap
protocol.

\section{Related Work}
\label{sec:related}

\noindent\textit{Byzantine-robust federated learning.}
Krum~\cite{blanchard2017machine} selects the update closest to its neighbors,
while coordinate-wise median and trimmed mean~\cite{yin2018byzantine} suppress
outliers via robust statistics. Their guarantees impose conditions on
the Byzantine fraction and on honest gradients. FLTrust~\cite{cao2020fltrust}
normalizes each update to the norm of a server update and weights it by
the positive part of their cosine similarity. Its error bound permits an
arbitrary number of malicious clients under its objective and sampling
assumptions, including independent root and client samples from a common
distribution. Divide-and-Conquer
(DnC)~\cite{shejwalkar2021manipulating} filters updates by spectral projection,
FLAME~\cite{nguyen2022flame} combines clustering, clipping, and noising against
backdoors, and FLDetector~\cite{zhang2022fldetector} flags clients whose
updates are inconsistent with their own history. ADAPT-R uses past
reputations to select clients and current alignment scores to weight
the received updates.

\noindent\textit{Client selection under attack.}
TrustBandit~\cite{deressa2024trustbandit} combines reputation scoring with
adversarial bandits for client selection, and MAB-RFL~\cite{wan2022shielding}
uses bandit-driven selection together with robust aggregation. ADAPT-R
monitors dispersion in stored reputations and selectively resets client
weights. For ADAPT-M, we bound Byzantine participation by tracking the
total weight assigned to honest clients between changes.

\noindent\textit{Dynamic participation and optimization.}
FLEX~\cite{li2026flex} combines EXP3 with Page--Hinckley change detection,
an adaptive threshold and system-level restart in changing client
environments. For ADAPT-M, the bound on Byzantine participation depends
on two conditions. Changes must be observable through the monitored
statistic, and the conditional mean scores of honest and adversarial
clients must be separated.

Wen et al.~\cite{wen2026rethinking} study Byzantine robustness under
time-varying participation. We keep the registered population fixed and
allow the adversary to change which identities are active in response to
the public history. The server chooses both the cohort and the monitoring
sample from that population.

Tian et al.~\cite{tian2026dynamic} analyze Byzantine-robust online
optimization with dynamic regret controlled by squared path-length under a
weak growth condition. Our comparator is a client chosen at a regime
boundary. The loss of interest is the selected slot's alignment shortfall relative to
that client, whereas dynamic optimization regret compares objective
values along a sequence of minimizers.

\noindent\textit{Non-stationary and switching bandits.}
Fixed Share~\cite{adamskiy2016closer} and
Exp3.S~\cite{auer2002nonstochastic} track switching comparators by
redistributing weight without requiring an explicit alarm. Under signature
separation, ADAPT-M also locates changes and bounds the expected number of
selections made during detection delays. Sliding-window and discounted
UCB~\cite{garivier2008upper,kocsis2006discounted} forget older observations.
Other approaches~\cite{liu2018change,cao2019nearly,besson2022efficient,auer2019adaptively}
test for changes and adapt sampling to piecewise-stationary
rewards. In Byzantine FL the rewards of attacking clients can vary
adaptively within a regime. ADAPT-M monitors the variance of an independent
sample, while ADAPT-R uses stored reputations. The limited-observation setting of
Seldin et al.~\cite{seldin2014prediction} motivates the feedback-budget
comparison. Theorem~\ref{thm:lower_bound} gives a self-contained construction
for our fixed-instance comparator and full score-feedback budget.

\noindent\textit{Clustered and hierarchical methods.}
IFCA~\cite{ghosh2020efficient}, FeSEM~\cite{long2023multi}, and
CFL~\cite{sattler2020clustered} cluster clients to address statistical
heterogeneity, and active selection in clustered FL~\cite{huang2023active}
reduces communication; all assume benign participants. Hierarchical and
structured bandits~\cite{lu2010contextual,cesa2013gang} exploit structure among
arms in benign settings. In ADAPT-R, clustering shapes reputation-based
allocation. In ADAPT-M, a partition implements the sampling distribution,
and the regret guarantee holds for every partition.

\noindent\textit{Change-point detection.}
Classical sequential detection theory studies false alarms and detection
delay~\cite{lorden1971procedures,basseville1993detection,tartakovsky2014sequential,lai1998information}.
The ADAPT detector accumulates thresholded differences between recent and
historical variance averages. Because the windows overlap, its increments
are dependent. Our proof controls all window averages simultaneously
and does not invoke likelihood-ratio CUSUM optimality.

Table~\ref{tab:comparison} distinguishes the information used by each
method from the quantity its analysis or evaluation addresses.

\begin{table*}[t]
\centering
\caption{Feedback and objectives of related methods. The final column
identifies the result relevant to client selection. Each result depends
on the assumptions of its respective model.}
\label{tab:comparison}
\small
\setlength{\tabcolsep}{4pt}
\begin{tabularx}{\linewidth}{@{}>{\raggedright\arraybackslash}p{0.27\linewidth}
 >{\raggedright\arraybackslash}X >{\raggedright\arraybackslash}X@{}}
\toprule
\textbf{Method} & \textbf{Information and decision} & \textbf{Scope of result} \\
\midrule
Krum / Median~\cite{blanchard2017machine,yin2018byzantine}
 & Distances or coordinate ranks within a cohort
 & Robust gradient estimation under contamination assumptions \\
FLTrust~\cite{cao2020fltrust}
 & Alignment with a trusted server update
 & Model error under reference and objective assumptions \\
TrustBandit / MAB-RFL~\cite{deressa2024trustbandit,wan2022shielding}
 & Feedback from participating clients guides future selection
 & Client selection under Byzantine attacks \\
FLEX~\cite{li2026flex}
 & Contribution changes trigger system-level restart
 & Regret in dynamic client environments \\
Fixed Share / Exp3.S~\cite{adamskiy2016closer,auer2002nonstochastic}
 & Weight sharing across experts or arms
 & Tracking a switching comparator \\
\midrule
\textbf{ADAPT-R}
 & Stored reputations, quota allocation and selective restart
 & Filter response, stale-score error and experimental performance \\
\textbf{ADAPT-M}
 & Independent fresh scores and full restart
 & Detection delay, switching score regret and Byzantine slot count \\
\bottomrule
\end{tabularx}
\end{table*}

\section{Problem Formulation}
\label{sec:problem}

Table~\ref{tab:notation} summarizes the principal notation.

\begin{table}[t]
\centering
\caption{Principal notation.}
\label{tab:notation}
\vspace{0.5em}
\footnotesize
\begin{tabular}{@{}c>{\raggedright\arraybackslash}p{0.68\columnwidth}@{}}
\toprule
\textbf{Symbol} & \textbf{Description} \\
\midrule
$N$, $T$ & Number of clients; training horizon (rounds) \\
$K$ & Upper bound on adversarial regime changes \\
$\mathcal{B}_t$, $\rho_t$ & Attacking set at round $t$; $\rho_t=|\mathcal{B}_t|/N$ \\
$A_t$, $m$ & Cohort and slot count. ADAPT-R uses distinct clients and ADAPT-M permits repeats. \\
$M_t$, $m_{\mathrm{mon}}$ & Uniform monitoring sample; $m_{\mathrm{mon}}=|M_t|$ \\
$s_{i,t}$ & Alignment score of client $i$ at round $t$ (Eq.~\eqref{eq:raw_score}) \\
$R_{i,t}$, $\tilde R_{i,t}$ & Forgetting reputation; discounted reputation \\
$V_t$, $\sigma^2_t$ & Monitored score variance; its conditional mean (signature) \\
$\Delta$, $\Delta_\sigma$, $\xi$ & Score margin; signature shift; within-regime signature drift \\
$W$, $h$, $\delta$ & CUSUM window, threshold, drift allowance \\
$k_t$, $\lambda$, $\gamma$ & Number of clusters; discount factor; forgetting rate \\
\bottomrule
\end{tabular}
\end{table}

\subsection{Federated Learning Setup}

A server coordinates $N$ clients $\mathcal{S}=\{1,\dots,N\}$. Client $i$ holds a
local dataset $D_i$, and the training objective is
\begin{equation}
    \min_{\theta} F(\theta)
    = \sum_{i=1}^{N} \frac{|D_i|}{\sum_{j}|D_j|} F_i(\theta),
\end{equation}
where $F_i(\theta)=|D_i|^{-1}\sum_{(x,y)\in D_i}\ell(f_\theta(x),y)$.
In round $t$ the server broadcasts $\theta_t$. We use the descent-direction
convention: a model difference is $\theta_t-\theta_{i,t}^{\mathrm{local}}$,
so the server subtracts the aggregated update. Each client $i$ that is asked to
participate returns an update $g_i^{(t)}$ (for honest clients, a local gradient
or a model difference obtained by local SGD). Client data are statistically
heterogeneous. The experiments use Dirichlet label
partitioning~\cite{hsu2019measuring}. In the analysis, heterogeneity can
affect score separation, signature drift and reference bias.

\subsection{Server-Computed Alignment Scores}
\label{sec:reward_model}

The server holds a reference dataset $D_0$ with empirical loss $F_0$ and
computes the reference gradient $g_0^{(t)}=\nabla F_0(\theta_t)$. For every
update it receives, it computes the bounded alignment score
\begin{equation}
\label{eq:raw_score}
s_{i,t}
=
\frac{1+\cos\big(g_i^{(t)},g_0^{(t)}\big)}{2}\in[0,1].
\end{equation}
The server computes each score directly from the submitted update
and keeps the reference gradient private. Section~\ref{sec:discussion}
examines how the choice of $D_0$ affects the alignment margin and
the bias of the reference gradient.

\subsection{Threat Model}

\begin{definition}[Regime-structured adaptive adversary]
\label{def:adversary}
The adversary controls a set of compromised clients. A client is
\emph{active} in round $t$ if it is committed to supplying an adversarial
update when queried. Dormant compromised clients would supply honest updates
and are treated as honest in that round. Let
$\mathcal{B}_t\subseteq\mathcal{S}$ denote the active set and
$\rho_t=|\mathcal{B}_t|/N\le\rho_{\max}<1/2$. Let $K$ be a deterministic upper bound on the number of changes. There are
$\kappa\le K$ realized boundaries $0<\tau_1<\cdots<\tau_\kappa<T$,
with $\tau_0=0$ and $\tau_{\kappa+1}=T$. Each boundary is the last round
before a new regime. On each nonempty regime
$I_\ell=\{\tau_\ell+1,\ldots,\tau_{\ell+1}\}$, the active set is constant.
We denote it by $\mathcal B^{(\ell)}:=\mathcal B_t$ for $t\in I_\ell$.
Set $\tau_\ell=T$ for $\kappa+1\le\ell\le K+1$ and pad unused active
sets with $\emptyset$, so unused intervals are empty. Length conditions below
concern nonempty regimes.

The adversary
\begin{enumerate}[leftmargin=*, nosep]
\item knows the algorithm and observes the public history $\mathcal{P}^{\mathrm{pub}}_{t-1}$,
which comprises all past global models, cohorts $A_s$, monitoring samples
$M_s$, and alarm times;
\item using its own randomness and the public history $\mathcal P^{\mathrm{pub}}_t$ at the end of round $t$,
decides whether a new regime begins in round $t+1$ and commits its active set
before the server draws that round's fresh randomness;
\item within a regime, crafts every active client's update in every round as an
arbitrary function of $\mathcal{P}^{\mathrm{pub}}_{t-1}$ and its own randomness, possibly
heterogeneously across clients and in collusion; and
\item cannot observe the server's fresh randomness in round $t$, the honest
clients' data or updates, $D_0$, or $g_0^{(t)}$ before committing its updates
for round $t$.
\end{enumerate}
\end{definition}

The model allows heterogeneous, adaptive and colluding attackers.
The parameter $K$ bounds the number $\kappa$ of changes in the active
set. The score-signature condition below imposes a separate restriction
on the observable effect of those changes. For example, clients may
build a favorable reputation by submitting honest updates and then
begin attacking simultaneously. Their coordinated activation defines
one change point. Gradual activation produces a sequence of smaller
changes. The next proposition quantifies the effect of unrestricted
reassignment on Byzantine participation.

\begin{proposition}[Necessity of regime structure]
\label{prop:necessity}
Let $m\le N-\lfloor\rho N\rfloor$, and suppose the adversary may choose
$\mathcal{B}_t$ with $|\mathcal{B}_t|=\lfloor\rho N\rfloor$ afresh in every round
as a function of $\mathcal{P}^{\mathrm{pub}}_{t-1}$. There exists an oblivious randomized adversary of this form such that
every policy selecting $m$ distinct clients before current-round feedback satisfies
\[
\mathbb{E}\Big[\textstyle\sum_{t=1}^{T}|A_t\cap\mathcal{B}_t|\Big]
\;\ge\;\frac{\lfloor\rho N\rfloor}{N}\,m\,T ,
\]
whereas an oracle that knows $\mathcal{B}_t$ selects no attacking client.
\end{proposition}

\begin{proof}
Let the adversary draw $\mathcal{B}_t$ in every round uniformly at random among
the subsets of size $\lfloor\rho N\rfloor$, independently of the history
and the selector's randomness. For any policy, each selected client
is active with probability $\lfloor\rho N\rfloor/N$. Hence
$\mathbb{E}|A_t\cap\mathcal{B}_t|=m\lfloor\rho N\rfloor/N$. Summing over $t$
proves the bound. A history-dependent adversary can attain at least
this expectation by choosing the $\lfloor\rho N\rfloor$ clients with
the highest conditional inclusion probabilities given
$\mathcal{P}^{\mathrm{pub}}_{t-1}$.
For selection with replacement, apply the same argument to each slot's
indicator of Byzantine membership: its expected sum is again
$mT\lfloor\rho N\rfloor/N$, and an oracle can always draw an honest client.
\end{proof}

When $K=T-1$, even an oblivious randomized adversary can force the
expected number of Byzantine selections to grow linearly in $T$
(Proposition~\ref{prop:necessity}).

\subsection{Separation and Signature Assumptions}

The conditional assumptions below specify the scope of the formal guarantees.
ADAPT-R does not require their numerical parameters as algorithm inputs.

Let $\mathcal{F}_{t-1}$ be the pre-round analysis filtration, containing
the server and public histories, past regime boundaries, and the
adversary's already committed boundary decision and active set for round $t$. This enlargement is for analysis; the policy does not observe private
adversarial state. In particular, the boundaries are stopping times in
this enlarged filtration and $\mathbb I[\tau_\ell<t]$ is
$\mathcal F_{t-1}$-measurable. For ADAPT-M, fresh monitoring and selection
randomness are independent of the potential score vector conditional on
this filtration. Let
$\mu_{i,t}=\mathbb{E}[s_{i,t}\mid\mathcal{F}_{t-1}]$ be the conditional mean
score of client $i$.

\begin{assumption}[Score margin]
\label{assump:margin}
There exist $0\le\mu_b<\mu_h\le1$ such that, for all $t$, $\mu_{i,t}\ge\mu_h$
for $i\notin\mathcal{B}_t$ and $\mu_{i,t}\le\mu_b$ for $i\in\mathcal{B}_t$.
We write $\Delta=\mu_h-\mu_b$.
\end{assumption}

The margin separates every honest conditional mean from every active
attacker's conditional mean. It allows arbitrary changes in the ranking
of honest clients and overlap of realized scores. Poor reference data or
alignment-preserving attacks can invalidate this condition.
Theorem~\ref{thm:upper_bound} controls score regret without the margin.
Theorem~\ref{thm:direct_participation} uses it to control the probability
mass assigned to active clients.

\noindent\textit{Fresh monitoring channel and signature (ADAPT-M).}
In each round the server draws $M_t\subseteq\mathcal{S}$ uniformly without
replacement, independently of selection and of the round-$t$ potential score vector
conditional on the pre-round information, with
$|M_t|=m_{\mathrm{mon}}\ge2$. It requests updates from $A_t\cup M_t$ with
identical messages. The analysis assumes a common potential update for
each queried client regardless of its role. Identical messages conceal
the request type, but the conditional independence of the potential score
vector and the draws is a separate modeling assumption.
The server computes the unbiased sample variance
\begin{equation}
\label{eq:monitor_stat}
V_t=\frac{1}{m_{\mathrm{mon}}-1}\sum_{i\in M_t}\big(s_{i,t}-\bar s_{M_t}\big)^2\in[0,\tfrac12].
\end{equation}
We call $\sigma^2_t=\mathbb{E}[V_t\mid\mathcal{F}_{t-1}]$ the \emph{signature}
of round $t$. Lemma~\ref{lem:signature} expresses it in terms of the
attackers' behavior.

\begin{assumption}[Signature separation]
\label{assump:signature}
There are levels $\bar\sigma^2_0,\ldots,\bar\sigma^2_\kappa$,
$\Delta_\sigma>0$ and $0\le\xi\le\Delta_\sigma/32$ such that
(i) $|\sigma^2_t-\bar\sigma^2_\ell|\le\xi$ for every $t\in I_\ell$,
$0\le\ell\le\kappa$, and (ii)
$|\bar\sigma^2_{\ell+1}-\bar\sigma^2_\ell|\ge\Delta_\sigma$ for every
$0\le\ell<\kappa$.
\end{assumption}

The drift budget $\xi$ absorbs both the slow evolution of honest scores as the
model trains and any within-regime manipulation by the adversary. A change that
violates (ii) need not be detected by this signature. Proposition~\ref{prop:confinement}
characterizes such changes when the attacking fraction grows.

\noindent\textit{Identity swaps.}
Suppose the active set changes from clients 1--40 to clients 41--80.
If the joint score law is unchanged up to a permutation, the variance
signature has zero shift. A permutation-invariant score statistic
cannot identify the swap. Two ADAPT-R mechanisms still operate without
an alarm. A strongly misaligned update receives a small unnormalized
alignment factor in the current round (Eq.~\eqref{eq:asymmetric_penalty}).
Its normalized weight also depends on the other updates and client data
sizes. Each new observation reduces the contribution of the previous
reputation by a factor $1-\gamma$ (Eq.~\eqref{eq:reputation_def}).
An unobserved client retains its reputation. Section~\ref{sec:theory:descent}
quantifies the effect of a replacement on the normalized aggregate.

\subsection{Selection and Security Objectives}

ADAPT-M draws $m$ conditionally independent slots from $p_t$. Thus $A_t$ is
a multiset for the score objective; each distinct client uploads only once,
and repeated selections count with multiplicity. ADAPT-R instead uses $m$
distinct clients. Let $I_t\sim p_t$ be one slot. For a fixed instance $P$,
expectations include policy and within-instance randomness, including the
adversary's randomized choices. An external distribution over hard instances
is used only in the lower-bound proof.

The fixed-client switching score regret is
\begin{equation}
\label{eq:regret}
\mathrm{Reg}_T=\sum_{\ell=0}^{K}\max_{i\in\mathcal S}
\mathbb E_P\!\left[\sum_{t\in I_\ell}s_{i,t}\right]
-\mathbb E_P\!\left[\sum_{t=1}^{T}s_{I_t,t}\right].
\end{equation}
This is the objective of the minimax comparison. It does not by itself bound
Byzantine participation: a fixed client's unconditional expectation can
average over different attacking sets, and gains among honest clients can
offset losses from choosing attackers.

For the security analysis, let $J_\ell\in\mathcal S$ be
$\mathcal F_{\tau_\ell}$-measurable and then fixed throughout $I_\ell$.
Such a comparator may use the committed active set and is an analytical
benchmark, not information supplied to the algorithm. Define
\begin{equation}
\label{eq:predictable_regret}
R_T(J)=\mathbb E_P\!\left[
\sum_{\ell=0}^{K}\sum_{t\in I_\ell}(s_{J_\ell,t}-s_{I_t,t})\right].
\end{equation}
When $J_\ell\notin\mathcal B^{(\ell)}$ almost surely, we call it a
predictable honest comparator. The expected Byzantine slot count is
\begin{equation}
\label{eq:contamination_count}
C_T=\mathbb E_P\sum_{t=1}^{T}\mathbb I[I_t\in\mathcal B_t]
=\mathbb E_P\sum_{t=1}^{T}\sum_{i\in\mathcal B_t}p_{i,t}.
\end{equation}
Proposition~\ref{cor:contamination} relates this count to comparator regret
for a general selector. Theorem~\ref{thm:direct_participation} bounds it
directly for ADAPT-M. Proposition~\ref{prop:descent} separately studies
the resulting weighted update.

\section{ADAPT-R: Reputation-Based Client Selection}
\label{sec:practical}

ADAPT-R (Reputation-based ADAPT) is the client-selection method evaluated
in Section~\ref{sec:experiments}. The server requests updates only from
the selected cohort. Stored reputations guide future selection, while
current scores determine the alignment factors in the model update.

Algorithm~\ref{alg:adapt_r} specifies the sequence of decisions.
The reference implementation below fixes the monitoring population,
quota allocation, weight updates and restart rules. Section~\ref{sec:exp:protocol}
distinguishes these conventions from the settings documented for the
reported experiments.

\begin{algorithm}[t!]
\caption{\textsc{ADAPT-R}: reputation-based client selection.}
\label{alg:adapt_r}
\begin{algorithmic}[1]
\State \textbf{Inputs} $N,T,m,\theta_1,D_0,\eta_{\mathrm{s}},p,\gamma,\lambda,\lambda_{\mathrm{post}},S,W,h$, selector rates $\eta_C,\eta_I$, initial drift $\delta_0$ and seed
\State $R_{i,0},\tilde R_{i,0}\gets\tfrac12$ for all $i$. Set all selection weights to one, $(\alpha_0,\beta_0)\gets(1,9)$ and $\hat\rho_0\gets0.1$
\State $k_1\gets\lceil\sqrt N\rceil$. Initialize a balanced random partition $\mathcal C_1$ and set $G,\hat\tau\gets0$
\For{$t=1$ to $T$}
  \State Draw $m$ distinct clients $A_t$ using $\mathcal C_t$, $\hat\rho_{t-1}$ and the pre-round weights (Sec.~\ref{sec:practical_selection})
  \State Request updates from $A_t$; compute $g_0^{(t)}$ and all defined alignment scores (Eq.~\eqref{eq:raw_score})
  \State Update $R_{i,t},\tilde R_{i,t}$ at observed clients and retain all other values. Compute $V_t^R(\mathcal S)$ and $\hat\rho_t$
  \State $(k_{t+1},\mathcal C_{t+1})\gets(k_t,\mathcal C_t)$; $\mathrm{alarm}\gets\mathrm{false}$
  \If{$t-\hat\tau>W+1$}
    \State Update $G$ by Eq.~\eqref{eq:cusum_statistic} using $V^R$ and the practical drift rule
    \If{$G>h\,\bar V^R_{\mathrm{hist}}(t)$}
      \State $\mathrm{alarm}\gets\mathrm{true}$; $\hat\tau\gets t$; $G\gets0$; apply Eq.~\eqref{eq:selective_restart}
      \State $k_{t+1}\gets f(\hat\rho_t)$; use $\lambda_{\mathrm{post}}$ for the next $W$ rounds
    \EndIf
  \EndIf
  \If{$\mathrm{alarm}$ or $t\bmod S=0$}
    \State Form partition $\mathcal C_{t+1}$ with $k_{t+1}$ clusters (Sec.~\ref{sec:clustering_details})
  \EndIf
  \State Transfer weights to $\mathcal C_{t+1}$ and update both levels by Eqs.~\eqref{eq:hier_rewards}--\eqref{eq:selector_update}
  \State $\theta_{t+1}\gets$ aggregate $A_t$ via Eq.~\eqref{eq:rep_aggregation}
\EndFor
\State \textbf{Output:} $\theta_{T+1}$
\end{algorithmic}
\end{algorithm}

\subsection{Current-Score Aggregation}\label{sec:aggregation}
Both formulations use the same current-score aggregation rule.
Following FLTrust~\cite{cao2020fltrust}, each selected update is rescaled to
the norm of the reference gradient,
$\hat g_i=(\|g_0^{(t)}\|/\|g_i^{(t)}\|)\,g_i^{(t)}$, and the model is updated as
\begin{equation}
\label{eq:rep_aggregation}
\theta_{t+1}
=
\theta_t
-
\eta_{\mathrm{s}}
\sum_{i\in A_t}
\frac{|D_i|\,\phi(s_{i,t})}{\sum_{j\in A_t}|D_j|\,\phi(s_{j,t})}\,
\hat{g}_i,
\end{equation}
where $\eta_{\mathrm{s}}>0$ is the server step size and zero client
updates are discarded. The alignment factor is
$\phi(s)=\max\{10^{-3},\psi(s)\}$ with
\begin{equation}
\label{eq:asymmetric_penalty}
\psi(s)
=
\begin{cases}
s, & s \ge \tfrac{1}{2},\\
s^{\,p}, & s < \tfrac{1}{2},
\end{cases}
\qquad p\ge1.
\end{equation}
The floor makes the normalizer positive for a nonempty retained cohort
with positive data sizes. If $g_0^{(t)}=0$ (a stationary
point of $F_0$) or every update of the round is discarded, the model is left
unchanged in that round.
An update orthogonal to the reference gradient has $s=1/2$.
For $s\ge1/2$ the alignment factor is linear. Below this threshold,
the polynomial penalty applies subject to the floor. For a fixed
cohort, aggregation depends on current scores and client data sizes.

When either vector has zero norm, ADAPT-R retains the stored reputation
and ADAPT-M assigns the neutral score $s_{i,t}=1/2$. The margin and
signature assumptions apply to these rounds as well.
All sums in Eq.~\eqref{eq:rep_aggregation} and its descent certificate run
over the retained nonzero cohort entries. ADAPT-R uses distinct clients;
ADAPT-M counts repeated selection slots with multiplicity.

\subsection{Reputation and Composed Discounting}
\label{sec:temporal_discount}
On each observation of client $i$, ADAPT-R updates
\begin{equation}
\label{eq:reputation_def}
R_{i,t}=(1-\gamma)R_{i,t-1}+\gamma s_{i,t},\qquad R_{i,0}=\tfrac12,
\end{equation}
and otherwise retains $R_{i,t-1}$. For observation times
$u_{i,1}<\cdots<u_{i,n}$ through round $t$, the second stage at a fixed
discount $\lambda$ is
\begin{equation}
\label{eq:reputation_update}
\tilde R_{i,t}=\frac{\sum_{j=1}^n\lambda^{n-j}R_{i,u_{i,j}}}
{\sum_{j=1}^n\lambda^{n-j}},\qquad n\ge1.
\end{equation}
Initialize $\tilde R_{i,0}=1/2$ and $(P_i,Z_i)=(0,0)$. At each valid
observation, the reference implementation applies
\[
 (P_i,Z_i)\gets(\lambda_t P_i+R_{i,t},\,\lambda_t Z_i+1),
 \qquad \tilde R_{i,t}=P_i/Z_i .
\]
Both accumulators persist between observations and across alarms.
An alarm at $a$ sets $\lambda_t=\lambda_{\mathrm{post}}$ for
$a<t\le a+W$. Otherwise $\lambda_t=\lambda$. Thus a change in
discount affects subsequent updates without recomputing past weights.

Lemma~\ref{lem:discount} gives the exact observation-indexed response and
stationary variance of the composed filter, including the dependence between
successive reputations.

\subsection{Stored-Reputation Detection and Selective Restart}
The specified monitoring population is $Q_t=\mathcal S$ in every round,
including clients that have not uploaded a fresh update. Define
\begin{equation}
\label{eq:stored_stat}
V_t^R(\mathcal S)=\frac1{N-1}\sum_{i=1}^{N}(R_{i,t}-\bar R_t)^2.
\end{equation}
This population of stored values is refreshed only at selected clients.
Maintaining $S_t^R=\sum_iR_{i,t}$ and $H_t^R=\sum_iR_{i,t}^2$ yields
$V_t^R=(H_t^R-(S_t^R)^2/N)/(N-1)$ with $O(m)$ reputation updates per round,
without additional client requests.
For a variance sequence $V_t$, let $\hat\tau$ be the last alarm round,
initialized to zero, and define
\begin{equation}
\label{eq:variance_stats}
\begin{aligned}
\bar V_{\mathrm{cur}}(t)&=\frac1W\sum_{s=t-W}^{t-1}V_s,\\
\bar V_{\mathrm{hist}}(t)&=\frac{\sum_{s=\hat\tau+1}^{t-W-1}V_s}{t-W-\hat\tau-1}.
\end{aligned}
\end{equation}
At each eligible test round, update
\begin{equation}
\label{eq:cusum_statistic}
G_t=\max\{0,G_{t-1}+|\bar V_{\mathrm{cur}}(t)-\bar V_{\mathrm{hist}}(t)|-\delta\},
\end{equation}
and alarm if
\begin{equation}
\label{eq:cusum_threshold}
G_t>h\bar V_{\mathrm{hist}}(t).
\end{equation}
ADAPT-R uses $V_t^R$ in Eqs.~\eqref{eq:variance_stats}--\eqref{eq:cusum_threshold}
and tests when $t-\hat\tau>W+1$. Let $d_t$ denote the absolute
difference between the two averages. The first eligible test after
initialization or reset uses a nonnegative input $\delta_0$.
Subsequent tests use the median of earlier eligible $d_s$ since the
last reset. Both averages exclude round $t$. In particular, the first
test compares $V_1^R$ with the mean over rounds $2,\ldots,W+1$ and
requires $d_{W+2}>\delta_0+hV_1^R$ for an alarm.

On an alarm, the server resets the weights of clients with high
within-client variance before applying the reward update,
\begin{equation}
\label{eq:selective_restart}
w_i\gets\begin{cases}
w_i,&\widehat{\operatorname{Var}}_W(R_i)<\epsilon,\\
1,&\widehat{\operatorname{Var}}_W(R_i)\ge\epsilon.
\end{cases}
\end{equation}
Here $w_i=w^R_{i,t}$ before the reset. The within-client sample variance
uses the $W$ stored values ending at round $t$, including values carried
forward between observations. In contrast, $V_t^R$ measures dispersion
across clients. The reference implementation sets
$\epsilon=2\max_{1\le s\le W}V_s^R$ and recalibrates it after an alarm
at $a$ using $2\max_{a<s\le a+\lfloor W/2\rfloor}V_s^R$.
Recalibration affects only subsequent alarms. The reset preserves both
reputation histories.

\subsection{Hierarchical Selection and Weight Updates}
\label{sec:practical_selection}
The partition $\mathcal C_t=\{C_{1,t},\ldots,C_{k_t,t}\}$ and the
selection weights are fixed before round $t$ feedback. Assume $1\le m\le N$,
$1\le k_t\le N$ and positive capacities $c_j=|C_{j,t}|$.
Let $\omega_{j,t}>0$ denote the macro weight of cluster $j$ and
$w_{i,t}^{R}>0$ the micro weight of member $i$.
The reference implementation computes rewards on the partition that
will govern the next draw. For $C\in\mathcal C_{t+1}$, define
\begin{equation}
\label{eq:hier_rewards}
 \hat R_{C,t}=\frac{\sum_{i\in C}|D_i|\tilde R_{i,t}}
                      {\sum_{i\in C}|D_i|},
 \qquad \hat R_{i,t}=\tilde R_{i,t}.
\end{equation}
These averages include the retained reputations of clients absent
from $A_t$. A new cluster inherits the mean of its members' previous
cluster weights,
\begin{equation}
\label{eq:weight_transfer}
 b_{C,t}=\frac{1}{|C|}\sum_{j=1}^{k_t}|C\cap C_{j,t}|\,\omega_{j,t}.
\end{equation}
This rule preserves the weight of any unchanged cluster, even if its
index changes. Let $b_{i,t}$ be client $i$'s weight after any reset
in Eq.~\eqref{eq:selective_restart}. For a positive vector $b$ of length
$L$ and reward vector $r$, define
\begin{equation}
\label{eq:selector_update}
 [\mathcal U_\eta(b,r)]_j=
 \frac{b_j\exp\{\eta(r_j-\tfrac12)\}}
 {L^{-1}\sum_{\ell=1}^L b_\ell\exp\{\eta(r_\ell-\tfrac12)\}} .
\end{equation}
Apply $\mathcal U_{\eta_C}$ to the cluster weights and rewards
$(b_{C,t},\hat R_{C,t})_{C\in\mathcal C_{t+1}}$ to obtain
$\omega_{t+1}$, and $\mathcal U_{\eta_I}$ to
$(b_{i,t},\hat R_{i,t})_{i\in\mathcal S}$ to obtain $w^R_{t+1}$.
Both rates lie in $(0,1]$. Normalizing each level to mean one
preserves relative weights and gives the reset value a common scale.
The following allocation uses only weights available before the draw.

\noindent\textit{Nominal count.}
Set
\begin{equation}
\label{eq:quota_seed}
\begin{aligned}
L_t&=\min\{2,k_t,m\},\\
U_t&=\min\{k_t,m,\max(L_t,\lfloor k_t/2\rfloor)\},\\
z_t&=\min\{1,\max(0,2\hat\rho_{t-1})\},\\
k_{\mathrm{seed}}&=L_t+\lfloor(U_t-L_t)z_t\rfloor.
\end{aligned}
\end{equation}
Thus the admissible interval is nonempty: $k_{\mathrm{seed}}=1$ for $k_t=1$;
for $k_t=3$ and $m\ge2$, it equals 2. The clipped interpolation defines the
nominal count throughout the admissible range.

\noindent\textit{Capacity-aware eligibility.}
Rank clusters by decreasing macro weight, breaking ties by cluster index.
Start $S_t$ with the first $k_{\mathrm{seed}}$ clusters. While
$\sum_{j\in S_t}c_j<m$, append the next ranked cluster. This terminates since
total capacity is $N\ge m$. For example, at $k_t=50$ with size-two clusters
and $m=10$, a seed of two expands to at least five eligible clusters.

\noindent\textit{Capped apportionment.}
Initialize $q_j=0$ on $S_t$ and residual demand $r=m$. At each pass, let
$U$ be the unsaturated eligible clusters and compute
$x_j=r\omega_{j,t}/\sum_{u\in U}\omega_{u,t}$ for $j\in U$.
Allocate $\min\{c_j-q_j,\lfloor x_j\rfloor\}$ to each. Then give at most one
additional slot per still-unsaturated cluster in decreasing order of
$x_j-\lfloor x_j\rfloor$, with ties by cluster index, until residual demand
vanishes or that pass ends. Remove saturated clusters and repeat with the
remaining demand. Each unfinished pass allocates at least one slot and
residual capacity always covers residual demand. Consequently
\begin{equation}
\label{eq:quota_invariants}
\sum_{j\in S_t}q_j=m,\qquad 0\le q_j\le c_j.
\end{equation}
Without a binding capacity this is ordinary largest-remainder allocation.
Eligible clusters may receive zero quota; their count is distinct from the
number of represented clusters and from the partition size $k_t$.

For each eligible cluster, let $B$ be its set of clients already drawn
in this round. Until $|B|=q_j$, choose the next client $i\in C_{j,t}\setminus B$
with conditional probability
\begin{equation}
\label{eq:micro_draw}
 \Pr(i\text{ next}\mid j,B,\text{pre-round state})
 =\frac{w_{i,t}^{R}}
        {\sum_{u\in C_{j,t}\setminus B}w_{u,t}^{R}}.
\end{equation}
These are successive draw probabilities. A client's probability of
inclusion in the final cohort also depends on the quota and earlier
draws. For example, with capacities $(1,4,5)$, weights $(6,3,1)$,
$m=6$ and a seed of two, capacity forces admission of the third cluster.
The first pass assigns $(1,2,1)$ after rounding, and the second assigns
the remaining two slots to cluster 2 under the index tie rule, giving
$(1,4,1)$. This calculation illustrates the allocation convention.

\subsection{Adaptive Granularity and Suspicion Tracking}
\label{sec:adaptive_k}

For $N\ge2$, the number of clusters for the next round is reconsidered
on an alarm using the updated suspicion index $\hat\rho_t$. Define
\begin{equation}
\label{eq:granularity_function}
f(\hat{\rho}_t)=
\min\!\left\{N,\,
\begin{cases}
\max(\lceil\ln N\rceil,10), & \hat{\rho}_t\le0.2,\\
\lfloor\sqrt{N}\rfloor, & 0.2<\hat{\rho}_t\le0.4,\\
\lfloor N/2\rfloor, & \hat{\rho}_t>0.4.
\end{cases}\right\}.
\end{equation}
Set $k_{t+1}=f(\hat\rho_t)$ after an alarm and $k_{t+1}=k_t$
otherwise. The cap ensures $1\le k_{t+1}\le N$ even for $N<10$.
Let $n_t$ count clients with a reputation observation this round and
$z_t^{\mathrm{sus}}$ count those whose updated reputation falls below
$\tau_{\mathrm{rep}}=0.45$. With $(\alpha_0,\beta_0)=(1,9)$, the
discounted Beta pseudo-counts and their mean are
\begin{equation}
\label{eq:suspicion_update}
\begin{aligned}
 \alpha_t&=1+0.9(\alpha_{t-1}-1)+z_t^{\mathrm{sus}},\\
 \beta_t&=9+0.9(\beta_{t-1}-9)+n_t-z_t^{\mathrm{sus}},\\
 \hat\rho_t&=\alpha_t/(\alpha_t+\beta_t).
\end{aligned}
\end{equation}
For example, two suspicious observations among ten in round 1 give
$(\alpha_1,\beta_1)=(3,17)$ and $\hat\rho_1=0.15$.
The threshold lies below the typical honest reputation
($0.55$--$0.65$ under our partitions) and above that of sign-flipping
clients ($\approx0.3$).
Because the counts come from selected clients and the labels are thresholded
reputations, $\hat\rho_t$ is not an unbiased or calibrated estimate of the
population's active Byzantine fraction. It is a control variable for selection
and clustering. In particular, at $N=100$,
\begin{equation}
\label{eq:granularity_100}
f(\hat\rho_t)=\begin{cases}10,&\hat\rho_t\le0.4,\\50,&\hat\rho_t>0.4.\end{cases}
\end{equation}
At this population size, crossing $0.2$ leaves the cluster count unchanged.
The index still enters the next allocation through Eq.~\eqref{eq:quota_seed}.
Holding the index fixed can therefore affect allocation even in a run with
no alarm.

\subsection{Clustering Instantiation}
\label{sec:clustering_details}

A seeded random permutation assigns clients to initial groups whose
sizes differ by at most one. To form $\mathcal C_t$ subsequently, the
reference implementation uses up to $W$ rounds ending at $t-1$.
For each client it computes the mean and variance of both the stored
reputation and the most recent alignment score, together with the
mean absolute change between consecutive stored reputations.
A score starts at $1/2$ and persists until the next valid observation.
Standardizing each feature across clients gives $\mathbf f_{i,t}$.
The four within-partition objectives are maximized.
\begin{align*}
J_1(\mathcal{C}_t)
&=
\frac{1}{k_t}\sum_{j=1}^{k_t}\frac{1}{|C_{j,t}|}
\sum_{i\in C_{j,t}}\bar{R}_{i,t}
\tag*{\emph{(rep.\ level)}}\\
J_2(\mathcal{C}_t)
&=
-\frac{1}{k_t}\sum_{j=1}^{k_t}\frac{1}{|C_{j,t}|}
\sum_{i\in C_{j,t}}\|\mathbf{f}_{i,t}-\boldsymbol{\mu}_{j,t}\|^2
\tag*{\emph{(cohesion)}}\\
J_3(\mathcal{C}_t)
&=
-\mathrm{Gini}(|C_{1,t}|,\dots,|C_{k_t,t}|)
\tag*{\emph{(balance)}}\\
J_4(\mathcal{C}_t)
&=
-\frac{1}{k_t}\sum_{j=1}^{k_t}
\mathrm{Var}(\bar{R}_{i,t}: i\in C_{j,t})
\tag*{\emph{(homogeneity)}}
\end{align*}
Here $\boldsymbol{\mu}_{j,t}$ is the feature centroid and $\bar R_{i,t}$
is the windowed mean reputation. For the fifth objective, let
$\mathcal M$ range over one-to-one matchings between old and new clusters.
We maximize
\[
 J_{\mathrm{stab}}=\max_{\mathcal M}
 \sum_{(C,C')\in\mathcal M}|C\cap C'|-N .
\]
This counts the negative of the number of clients that change groups
after maximum-overlap matching. It is invariant to label permutations
and accommodates unequal numbers of groups.

Re-clustering occurs every $S$ rounds and after an alarm.
NSGA-III~\cite{deb2013evolutionary} uses a population of 100,
50 generations, $\eta_c=15$ and $\eta_m=20$. The reference implementation
repairs empty groups by moving a client from a nonsingleton group.
It rescales each objective to its observed range over the returned
nondominated candidates and selects the candidate nearest the
coordinatewise optimum in Euclidean distance. Constant objectives
contribute zero distance. The reported partitions satisfied
$\max_j|C_{j,t}|\le cN/k_t$ with $c\approx1.2$--$1.5$.

\begin{remark}[ADAPT-R parameter settings]
\label{rem:hyperparams}
The reported ADAPT-R settings are $W=50$, $h=4$, $\gamma=0.5$,
$\lambda=0.9$ ($\lambda_{\mathrm{post}}=0.8$ for $W$ rounds after alarms),
$p=7$, $S=20$, $\tau_{\mathrm{rep}}=0.45$, and a $\mathrm{Beta}(1,9)$ prior.
Section~\ref{sec:exp:ablation} specifies the interventions.
Lemma~\ref{lem:detection} gives the
separate sufficient conditions for ADAPT-M.
\end{remark}

\section{ADAPT-M: A Monitoring-Based Theoretical Extension}
\label{sec:method}

\subsection{Observation Order and Algorithm}
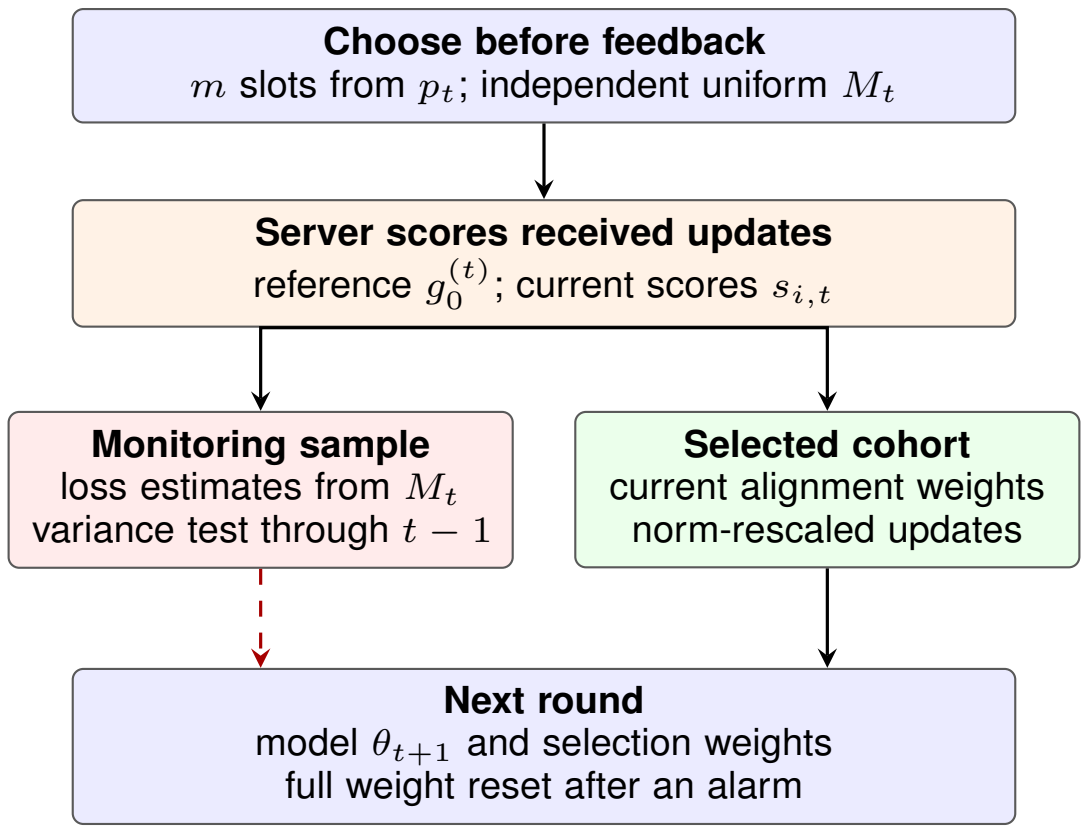
\begin{figure}[t]
\centering
\begin{tikzpicture}[
  >=stealth, node distance=0.5cm,
  box/.style={draw=black!65,rounded corners=2pt,align=center,
    font=\scriptsize\sffamily,minimum height=0.75cm,text width=2.7cm},
  flow/.style={->,semithick},
  signal/.style={->,semithick,dashed,red!65!black}]
\node[box,fill=blue!8,text width=6cm] (query)
  {\textbf{Choose before feedback}\\$m$ slots from $p_t$; independent uniform $M_t$};
\node[box,fill=orange!10,text width=6cm,below=of query] (score)
  {\textbf{Server scores received updates}\\reference $g_0^{(t)}$; current scores $s_{i,t}$};
\node[box,fill=red!8,text width=3.1cm,below left=0.55cm and 0.2cm of score.south] (det)
  {\textbf{Monitoring sample}\\loss estimates from $M_t$\\variance test through $t-1$};
\node[box,fill=green!8,text width=3.1cm,below right=0.55cm and 0.2cm of score.south] (agg)
  {\textbf{Selected cohort}\\current alignment weights\\norm-rescaled updates};
\node[box,fill=blue!8,text width=6cm,below=2.25cm of score] (next)
  {\textbf{Next round}\\model $\theta_{t+1}$ and selection weights\\full weight reset after an alarm};
\draw[flow] (query)--(score);
\draw[flow] (score.south)-|(det.north);
\draw[flow] (score.south)-|(agg.north);
\draw[signal] (det.south)--(det.south |- next.north);
\draw[flow] (agg.south)--(agg.south |- next.north);
\end{tikzpicture}
\caption{ADAPT-M chooses the cohort and monitoring sample before observing
scores. The monitor supplies the loss estimates and variance history.
Only cohort updates enter the model. Weight resets take effect before
the next draw.}
\label{fig:architecture}
\end{figure}

ADAPT-M (Monitoring-based ADAPT) extends the framework with a fresh,
selection-independent monitoring channel and a restarted exponential-weights
selector (Algorithm~\ref{alg:adapt}, Fig.~\ref{fig:architecture}).
It shares the server-computed scores and current-score aggregate of ADAPT-R,
while replacing stored-reputation feedback, quota-based selection, and
selective restart with the observation and update rules analyzed below.
Cohort choices and monitoring requests precede current-round feedback.
Monitoring scores update the selection weights, while only cohort updates
enter the aggregate. A fixed balanced partition suffices to implement
the sampling distribution.

\begin{algorithm}[t]
\caption{\textsc{ADAPT-M}: theoretical fresh-monitoring procedure.}
\label{alg:adapt}
\begin{algorithmic}[1]
\State \textbf{Input:} $N,T,m,m_{\mathrm{mon}},\theta_1,D_0$; partition $\mathcal C$; detector $(W,\delta,h)$; aggregate parameters $(\eta_{\mathrm{s}},p)$
\State $w_i\gets1$ for all $i$; local age $a\gets1$; $G\gets0$; $\hat\tau\gets0$
\For{$t=1$ to $T$}
  \State $e\gets\lfloor\log_2 a\rfloor$; $\eta_e\gets\sqrt{2m_{\mathrm{mon}}\ln N/(2^eN)}$
  \If{$a=2^e$} reset all $w_i\gets1$ \EndIf
  \State Draw $m$ independent slots $A_t$ using $p_{i,t}=w_i/\sum_jw_j$; independently draw uniform $M_t$ of size $m_{\mathrm{mon}}$
  \State Request one update per distinct client in $A_t\cup M_t$; compute reference gradient and server scores
  \State Compute fresh $V_t$ by Eq.~\eqref{eq:monitor_stat}; update weights by Eq.~\eqref{eq:loss_estimate} with $\eta=\eta_e$
  \State Aggregate only $A_t$ using Eq.~\eqref{eq:rep_aggregation}, obtaining $\theta_{t+1}$
  \State $\mathrm{alarm}\gets\mathrm{false}$
  \If{$t-\hat\tau>2W$}
    \State Update $G$ using Eqs.~\eqref{eq:variance_stats}--\eqref{eq:cusum_statistic} (windows ending at $t-1$)
    \If{$G>h\bar V_{\mathrm{hist}}(t)$} $\mathrm{alarm}\gets\mathrm{true}$ \EndIf
  \EndIf
  \If{$\mathrm{alarm}$}
    \State $\hat\tau\gets t$; $G\gets0$; $a\gets1$ \Comment{full reset next round}
  \Else \State $a\gets a+1$
  \EndIf
\EndFor
\State \textbf{Output:} $\theta_{T+1}$
\end{algorithmic}
\end{algorithm}

\subsection{Partition-Independent Selection}
\label{sec:hier_bandit}
For a partition $\{C_1,\ldots,C_k\}$, let
$W_{j,t}=\sum_{i\in C_j}w_{i,t}$. Draw cluster $j$ with probability
$W_{j,t}/\sum_\ell W_{\ell,t}$, then $i\in C_j$ with probability
$w_{i,t}/W_{j,t}$. The resulting client probability is exactly
$p_{i,t}=w_{i,t}/\sum_iw_{i,t}$, for every partition.
Between resets, the monitored loss estimates and updates are
\begin{equation}
\label{eq:loss_estimate}
\begin{aligned}
\hat\ell_{i,t}&=\frac{N}{m_{\mathrm{mon}}}(1-s_{i,t})\mathbb I[i\in M_t],\\
w_{i,t+1}&=w_{i,t}\exp(-\eta_e\hat\ell_{i,t}).
\end{aligned}
\end{equation}
They obey $\mathbb E[\hat\ell_{i,t}\mid\mathcal F_{t-1}]=1-\mu_{i,t}$ and
$\mathbb E[\hat\ell_{i,t}^2\mid\mathcal F_{t-1}]\le N/m_{\mathrm{mon}}$.
Only monitored weights change between resets. Within a restart segment,
doubling epochs have lengths $1,2,4,\ldots$ and start with uniform weights.
The algorithm does not need $K$ in advance.

\subsection{Fresh-Variance Detection and Full Restart}
\label{sec:changepoint}
ADAPT-M applies Eqs.~\eqref{eq:variance_stats}--\eqref{eq:cusum_threshold}
to the fresh-score variance $V_t$ of Eq.~\eqref{eq:monitor_stat}.
Testing begins only when $t-\hat\tau>2W$, so both windows contain at least
$W$ rounds. An alarm immediately resets $G$ and its baseline anchor and
resets all selection weights and the doubling age before round $t+1$.
The current update has already been selected and aggregated.
Lemma~\ref{lem:detection} gives sufficient tuning and regime lengths for
the detection guarantee.

\section{Theoretical Guarantees}
\label{sec:theory}

We analyze how smoothing and observation frequency affect ADAPT-R's
stored reputations. For ADAPT-M, we derive the variance signature and
bound detection delay, switching regret and Byzantine participation.
We then give a one-step descent condition for the shared aggregation
rule. Throughout,
$\mathcal F_{t-1}$ is the pre-round analysis filtration. Write $\mu_{i,t}$
and $v_{i,t}$ for conditional score means and variances, and $c_{ij,t}$ for
conditional covariances.

\subsection{Stored-Reputation Dynamics}
\label{sec:theory:filters}
The following lemma describes the response of ADAPT-R's two-stage
filter to a change in the mean score.

\begin{lemma}[Composed-filter response]
\label{lem:discount}
Let $0<\gamma<1$. Index one client's observations by $n$ and write $X_n$ for
its raw score,
$a=1-\gamma$, $R_n=aR_{n-1}+(1-a)X_n$,
$Z_n=\sum_{j=1}^n\lambda^{n-j}$, and
$\tilde R_n=Z_n^{-1}\sum_{j=1}^n\lambda^{n-j}R_j$.
Suppose $\lambda\in(0,1)$ is fixed and, after observation $n_0\ge1$,
$\mathbb E[X_n\mid\mathcal G_{n-1}]=\mu_+$, where $\mathcal G_n$ is the
observation-indexed history. Conditional on $\mathcal G_{n_0}$, set
$b_R=R_{n_0}-\mu_+$ and $b_S=\tilde R_{n_0}-\mu_+$. For $r\ge1$,
\begin{equation}
\label{eq:composed_finite}
\mathbb E[\tilde R_{n_0+r}\mid\mathcal G_{n_0}]-\mu_+
=\frac{\lambda^rZ_{n_0}b_S+b_RS_r}{Z_{n_0+r}},
\end{equation}
where
\begin{equation}
S_r=\sum_{k=1}^r\lambda^{r-k}a^k
=\begin{cases}
a(\lambda^r-a^r)/(\lambda-a),&\lambda\ne a,\\
ra^r,&\lambda=a.
\end{cases}
\end{equation}
In the steady-history limit, if both pre-change means equal $\mu_-$, the
unconditional post-change bias is $(\mu_--\mu_+)B_r$, with
\begin{equation}
\label{eq:composed_response}
B_r=\begin{cases}
\lambda^r+(1-\lambda)a(\lambda^r-a^r)/(\lambda-a),&\lambda\ne a,\\
\lambda^r[1+(1-\lambda)r],&\lambda=a.
\end{cases}
\end{equation}
For i.i.d.\ stationary raw observations of variance $v$, the steady-state
variance is
\begin{equation}
\label{eq:composed_variance}
\operatorname{Var}(\tilde R)
=v\,\frac{\gamma}{2-\gamma}\frac{1-\lambda}{1+\lambda}
\frac{1+a\lambda}{1-a\lambda}.
\end{equation}
\end{lemma}

\begin{proof}
The first-stage conditional mean after $k$ observations is
$\mu_++a^kb_R$. Split the numerator of the second stage into its pre-change
history, multiplied by $\lambda^r$, and its $r$ new terms. Subtract
$\mu_+Z_{n_0+r}$ to obtain Eq.~\eqref{eq:composed_finite}; the geometric sum
gives $S_r$. As $n_0\to\infty$, $Z_{n_0}$ and $Z_{n_0+r}$ tend to
$1/(1-\lambda)$, giving Eq.~\eqref{eq:composed_response} after taking
pre-history expectations. At stationarity the impulse coefficients of the
composed linear filter are
$h_k=\gamma(1-\lambda)\sum_{j=0}^ka^j\lambda^{k-j}$.
Independence gives variance $v\sum_{k\ge0}h_k^2$. Summing the geometric series
gives Eq.~\eqref{eq:composed_variance}, including $a=\lambda$ by continuity.
\end{proof}

The larger of $a$ and $\lambda$ determines the asymptotic decay rate.
When the two coincide, the response also contains a polynomial factor.
For $\gamma=0.5$, the bias after a step change from steady state first
falls below half its initial magnitude after 8 observations at
$\lambda=0.9$ and 5 at $\lambda=0.8$. The corresponding number of rounds
depends on how often the client is observed. These calculations assume
a fixed discount throughout the history, so they do not bound recovery
under a temporary discount change. The i.i.d.\ assumption applies
solely to the filter variance calculation.

\subsection{Fresh Coverage and Stored Monitoring}
\label{sec:theory:stored}

\begin{theorem}[Fresh-coverage limitation]
\label{thm:coverage}
Condition on a common observed history and server state at a change boundary
$\tau$, and consider two
worlds $P_0,P_1$ that differ only in the post-change feedback of a fixed set
$U$ of clients. The server observes only the fresh feedback it queries and
quantities computed from its transcript. Whenever their histories agree,
both worlds have identical conditional feedback laws outside $U$. Let $Q_t$
be the queried set, chosen before current feedback, and
$H_U=\inf\{t>\tau:Q_t\cap U\ne\emptyset\}$, with $\inf\emptyset=\infty$.
For any transcript-adapted alarm rule $\nu$ initialized after this common
history and any integer $1\le d\le T-\tau$,
\begin{equation}
\label{eq:coverage_limit}
P_1(\nu\le\tau+d)\le P_0(\nu\le\tau+d)+P_1(H_U\le\tau+d).
\end{equation}
All probabilities are conditional on the stated common history. In
particular, if the first term is at most $\alpha$ and $U$ is never queried
in this interval, detection probability is at most $\alpha$.
\end{theorem}

\begin{proof}
Couple the policy's random coins in the two worlds. For equal histories,
couple their identical outside-$U$ feedback to be equal. By induction the
queries, stored states, and alarm decisions agree until the first query of
$U$. Thus the indicator of an alarm by $\tau+d$ can differ between the two
coupled transcripts only on $\{H_U\le\tau+d\}$. Taking expectations of this
indicator difference gives Eq.~\eqref{eq:coverage_limit}. The coupling's
query-hitting event has the $P_1$ marginal law, as required.
\end{proof}

Forced exploration and uniform cohort sampling can both provide the
fresh observations required by Theorem~\ref{thm:coverage}. ADAPT-M
provides coverage independently of cohort selection. The probability
that its monitoring samples miss $U$ for $d$ consecutive rounds is
\begin{equation}
\label{eq:monitor_coverage}
r_U^d,\qquad
r_U=\frac{\binom{N-|U|}{m_{\mathrm{mon}}}}{\binom N{m_{\mathrm{mon}}}},
\end{equation}
where the numerator is zero if $N-|U|<m_{\mathrm{mon}}$.
Cohort queries can further reduce this probability. Detection also
requires a change in an observable statistic.

The following result applies to ADAPT-R without an independence assumption on
its selection policy. Let $s_{i,t}$ denote the potential current score, whether
or not client $i$ is observed. For this comparison only, extend an undefined
cosine score by $1/2$ without updating the reputation. Let
$e_{i,t}=|R_{i,t}-s_{i,t}|$. These errors are analytical quantities, not
observable confidence bounds for unselected clients.

\begin{proposition}[Stored-monitor discrepancy]
\label{prop:stored_monitor}
For any $Q\subseteq\mathcal S$ of size $r\ge2$, let $V_t(Q)$ be the unbiased
sample variance of the fresh scores on $Q$. Then, pathwise,
\begin{equation}
\label{eq:stored_gap}
|V_t^R(Q)-V_t(Q)|\le\frac{2}{r}\sum_{i\in Q}e_{i,t}.
\end{equation}
If, conditional on a fixed stored vector $R_t$, $Q$ is drawn uniformly without
replacement, then
\begin{equation}
\label{eq:stored_unbiased}
\mathbb E_Q[V_t^R(Q)\mid R_t]
=\frac{1}{N-1}\sum_{i=1}^N(R_{i,t}-\bar R_t)^2.
\end{equation}
This unbiasedness concerns the stored population, not the fresh score
population. Moreover, let $u_i(t)$ be client $i$'s last observation round, using
$u_i(t)=0$ and $s_{i,0}=R_{i,0}$ if it has never been observed. Then
\begin{equation}
\label{eq:age_error}
e_{i,t}\le e_{i,u_i(t)}+
\sum_{v=u_i(t)+1}^{t}|s_{i,v}-s_{i,v-1}|.
\end{equation}
\end{proposition}

\begin{proof}
For $x\in[0,1]^r$ its unbiased sample variance is
$[r(r-1)]^{-1}\sum_{i<j}(x_i-x_j)^2$.
For two such vectors $x,y$,
$|(x_i-x_j)^2-(y_i-y_j)^2|\le2(|x_i-y_i|+|x_j-y_j|)$.
Every coordinate appears in $r-1$ pairs, giving Eq.~\eqref{eq:stored_gap}.
Uniform pair-inclusion probabilities give Eq.~\eqref{eq:stored_unbiased}.
Between observations $R_{i,t}=R_{i,u_i(t)}$; the triangle inequality and a
telescoping sum give Eq.~\eqref{eq:age_error}.
\end{proof}

To isolate the effect of staleness, consider a second detector on the
same sequence of models and potential scores. It applies ADAPT-R's test
to the full fresh variance $V_t(\mathcal S)$ without changing the cohort
or the training trajectory. This comparison uses the same test times
and threshold rule on both paths. It differs from ADAPT-M, which
subsamples the population and uses a longer warm-up.

\begin{proposition}[Stability of ADAPT-R alarm decisions]
\label{prop:alarm_stability}
Start the stored and fresh tests at a common anchor with $G=0$.
For $x\in\{R,F\}$ let $d_j^x$ be the absolute difference of the
recent and historical averages at eligible test $j$, $\delta_j^x$ the
drift allowance, and $L_j^x$ the historical average. Define the
pre-reset decision margin $B_j^x=G_j^x-hL_j^x$, with an alarm when
$B_j^x>0$. Suppose the mean error
$N^{-1}\sum_i e_{i,t}$ is at most $e$ in every round used by either
window up to test $j$. Up to and including the first alarm on either
path,
\begin{equation}
\label{eq:alarm_stability}
 |B_j^R-B_j^F|
 \le 2he+4je+\sum_{a=1}^j|\delta_a^R-\delta_a^F|.
\end{equation}
If the drifts are medians of the same indices of past $d_a^x$ since
the anchor, with identical initialization and median convention, the
right-hand side is at most $(2h+8j)e$. Whenever the absolute fresh
margin exceeds the applicable bound, the two decisions agree.
\end{proposition}

\begin{proof}
Before either path resets, each pair of corresponding windows has the
same indices. By Proposition~\ref{prop:stored_monitor} the averages
differ by at most $2e$, so $|L_j^R-L_j^F|\le2e$ and
$|d_j^R-d_j^F|\le4e$. The map $u\mapsto\max\{0,u\}$ is
1-Lipschitz. Thus the difference between the two accumulators grows by
at most $4e+|\delta_j^R-\delta_j^F|$ per test. Summing and accounting
for the threshold gives Eq.~\eqref{eq:alarm_stability}. Perturbing each
entry by at most $4e$ moves each order statistic, and hence the median,
by at most $4e$. The last statement follows by comparing signs.
\end{proof}

The bound identifies two sources of disagreement. Staleness changes
the threshold through the historical average and can also accumulate
over successive tests. If the margin condition holds at every eligible
test, the two detectors agree through the first alarm.
The error $e$ involves unobserved scores, so the result alone supplies
neither an online certificate nor a detection-delay guarantee for ADAPT-R.

\subsection{The Monitored Signature and Detector Evasion}
\label{sec:theory:signature}
\label{sec:theory:assumptions}

For a group $\mathcal{G}$ of clients, let $\bar\mu_{\mathcal{G}}$ be the mean of
$\mu_{i,t}$ over $\mathcal{G}$, and let
$\sigma^2_{\mathcal{G}}=|\mathcal{G}|^{-1}\sum_{i\in\mathcal{G}}[v_{i,t}+(\mu_{i,t}-\bar\mu_{\mathcal{G}})^2]$
be the score variance of a uniformly chosen member of $\mathcal{G}$. We write
$\mathcal{H}_t=\mathcal{S}\setminus\mathcal{B}_t$ for the honest group and
$\bar d_t=\bar\mu_{\mathcal{H}_t}-\bar\mu_{\mathcal{B}_t}$ for the attackers'
mean score deficit when $\mathcal B_t$ is nonempty. In clean rounds,
terms multiplied by the attacking fraction are defined as zero, without
assigning a mean to an empty group.

\begin{lemma}[Signature decomposition]
\label{lem:signature}
(a) For every round $t$,
\begin{equation}
\label{eq:signature_exact}
\begin{aligned}
\sigma^2_t={}&\frac{1}{N-1}\sum_{i}(\mu_{i,t}-\bar\mu_t)^2+\frac1N\sum_iv_{i,t}\\
&-\frac{1}{N(N-1)}\sum_{i\neq j}c_{ij,t},
\end{aligned}
\end{equation}
where $\bar\mu_t$ is the population mean of $\mu_{i,t}$.
(b) If honest scores are conditionally uncorrelated with all other scores
(an additional condition on their joint score law), then, even under arbitrary
collusion among attackers,
\begin{equation}
\label{eq:signature_lb}
\sigma^2_t\ \ge\ (1-\rho_t)\,\sigma^2_{\mathcal{H}_t}+\rho_t(1-\rho_t)\,\bar d_t^{\,2}.
\end{equation}
(c) If all scores are conditionally independent and the group statistics
$(\bar\mu_{\mathcal{H}},\sigma^2_{\mathcal{H}})$ and
$(\bar\mu_{\mathcal{B}},\sigma^2_{\mathcal{B}})$ are held fixed across the comparison as $\rho$ changes, then
\begin{equation}
\label{eq:pop_variance}
\sigma^2(\rho)=(1-\rho)\sigma^2_{\mathcal{H}}+\rho\,\sigma^2_{\mathcal{B}}+\rho(1-\rho)\bar d^{\,2}+O(1/N),
\end{equation}
and a change from $\rho$ to $\rho'$ shifts the signature by
\begin{equation}
\label{eq:variance_shift}
|\sigma^2(\rho')-\sigma^2(\rho)|
=|\rho'-\rho|\cdot\big|(1-\rho-\rho')\,\bar d^{\,2}+\sigma^2_{\mathcal{B}}-\sigma^2_{\mathcal{H}}\big|+O(1/N).
\end{equation}
\end{lemma}

\begin{proof}
(a) Write $V_t=\frac{1}{2m_{\mathrm{mon}}(m_{\mathrm{mon}}-1)}\sum_{j\neq k}(x_j-x_k)^2$
over the ordered pairs of sampled scores. Each ordered pair of distinct clients
$(a,b)$ is sampled with probability
$m_{\mathrm{mon}}(m_{\mathrm{mon}}-1)/(N(N-1))$, independently of the scores,
and $\mathbb{E}[(s_a-s_b)^2\mid\mathcal{F}_{t-1}]=(\mu_a-\mu_b)^2+v_a+v_b-2c_{ab}$.
Combining these with $\sum_{a\neq b}(\mu_a-\mu_b)^2=2N\sum_a(\mu_a-\bar\mu)^2$
and $\sum_{a\neq b}(v_a+v_b)=2(N-1)\sum_av_a$ yields
Eq.~\eqref{eq:signature_exact}.
(b) Let $\varepsilon_i=s_{i,t}-\mu_{i,t}$. The last two terms of
Eq.~\eqref{eq:signature_exact} equal
$\frac{1}{N(N-1)}\big[N\sum_iv_i-\mathrm{Var}(\sum_i\varepsilon_i)\big]$.
Under the hypothesis,
$\mathrm{Var}(\sum_i\varepsilon_i)=\sum_{\mathcal{H}}v_i+\mathrm{Var}(\sum_{\mathcal{B}}\varepsilon_i)$,
and by Cauchy--Schwarz
$\mathrm{Var}(\sum_{\mathcal{B}}\varepsilon_i)\le|\mathcal{B}|\sum_{\mathcal{B}}v_i\le N\sum_{\mathcal{B}}v_i$.
Hence the noise terms are at least $\frac1N\sum_{\mathcal{H}}v_i$. The first term
is at least $\frac1N\sum_i(\mu_i-\bar\mu)^2$. By the law of total variance this
equals the sum of $(1-\rho)$ times the dispersion of honest means, $\rho$ times
the dispersion of attacking means, and $\rho(1-\rho)\bar d^{\,2}$. Dropping the
attacking dispersion and adding the honest noise term gives
Eq.~\eqref{eq:signature_lb}.
(c) With independence, Eq.~\eqref{eq:signature_exact} is the law of total
variance up to the factor $N/(N-1)$ on the first term, which gives
Eq.~\eqref{eq:pop_variance}. Subtracting the expressions at $\rho'$ and $\rho$
and factoring out $\rho'-\rho$ gives Eq.~\eqref{eq:variance_shift}.
\end{proof}

Eq.~\eqref{eq:variance_shift} is first-order in the change of the adversary
fraction. It is \emph{not} uniformly bounded away from zero: the between-group
term $(1-\rho-\rho')\bar d^{\,2}$ can be offset when attackers make their scores
less dispersed than honest scores ($\sigma^2_{\mathcal{B}}<\sigma^2_{\mathcal{H}}$).
Proposition~\ref{prop:confinement} quantifies the resulting alignment
envelope while explicitly accounting for changes in honest dispersion.

\begin{proposition}[Signature preservation and honest-dispersion drift]
\label{prop:confinement}
Assume the conditional-uncorrelation hypothesis of
Lemma~\ref{lem:signature}(b). In a post-change round $t$ with active fraction
$\rho'>0$, let $v_H^+(t)=\sigma^2_{\mathcal H_t}$ and
$d_t=\bar\mu_{\mathcal H_t}-\bar\mu_{\mathcal B_t}$. If
$\sigma_t^2\le\bar\sigma_\ell^2+\xi'$, then
\begin{equation}
\label{eq:confinement_general}
d_t^2\le
\frac{\bar\sigma_\ell^2+\xi'-(1-\rho')v_H^+(t)}{\rho'(1-\rho')}.
\end{equation}
If the preceding regime is clean, its signature lies within $\xi$ of
$\bar\sigma_\ell^2$, and its honest dispersion is at most $v_H^-$, then
\begin{equation}
\label{eq:confinement}
d_t^2\le
\frac{\frac{N}{N-1}v_H^--(1-\rho')v_H^+(t)+\xi+\xi'}{\rho'(1-\rho')}.
\end{equation}
Consequently, if $v_H^-\le v_H^+(t)+\eta_H$ for $\eta_H\ge0$,
\begin{equation}
\label{eq:confinement_drift}
\begin{aligned}
|d_t|\le\Bigg[&\frac{v_H^+(t)}{1-\rho'}
 \left(1+\frac{1}{\rho'(N-1)}\right)\\
&+\frac{\frac{N}{N-1}\eta_H+\xi+\xi'}{\rho'(1-\rho')}\Bigg]^{1/2}.
\end{aligned}
\end{equation}
\end{proposition}

\begin{proof}
Combine Lemma~\ref{lem:signature}(b) in round $t$ with the assumed upper
bound on $\sigma_t^2$ to obtain Eq.~\eqref{eq:confinement_general}.
For a clean pre-change round $u$, Eq.~\eqref{eq:signature_exact} and
conditional uncorrelation give
$\sigma_u^2\le N\sigma_{\mathcal H_u}^2/(N-1)\le Nv_H^-/(N-1)$.
Hence $\bar\sigma_\ell^2\le Nv_H^-/(N-1)+\xi$; substitution proves
Eq.~\eqref{eq:confinement}. Finally use $v_H^-\le v_H^+(t)+\eta_H$,
collect the $v_H^+(t)$ terms, and take square roots.
\end{proof}

When honest dispersion is unchanged across the comparison, take $\eta_H=0$.
For $\rho'<1/2$, $\rho'N\gg1$ and negligible drift, the leading factor
on the post-change honest standard deviation is $1/\sqrt{1-\rho'}<\sqrt2$.
A decrease in honest-score dispersion during training can offset an
attack-induced variance increase. The term $\eta_H$ accounts for this
effect even when the honest score law is invariant to the identities
of the compromised clients. The bound concerns the attackers' mean
alignment across the population. Their aggregate influence also depends
on selection and normalization.

\subsection{Fresh-Monitor Detection Guarantees}
\label{sec:theory:detection}
In this subsection $W$ is a positive integer, $T\ge2$ and
$2\le m_{\mathrm{mon}}\le N$.
\begin{lemma}[False alarms and detection delay]
\label{lem:detection}
Let Assumption~\ref{assump:signature} hold and let every regime last at least
$4W+2$ rounds. Write $r=m_{\mathrm{mon}}$ and
$b_r=\lfloor r^2/4\rfloor/[r(r-1)]$. For ADAPT-M, set
$\varepsilon=\Delta_\sigma/16$, $\delta=2(\xi+\varepsilon)$, and choose
\begin{equation}
\label{eq:window_tuning}
W\ge \frac{128 b_r^2}{\Delta_\sigma^2}\ln(4T^2),
\qquad 0<h<W\Delta_\sigma/2 .
\end{equation}
With probability at least $1-1/(2T)$ there is exactly one alarm per
change and no other alarm. Its time satisfies
\[
\tau_\ell<\hat\tau_\ell\le\tau_\ell+D,\qquad
D=W+1+\lfloor 2h/\Delta_\sigma\rfloor\le2W .
\]
\end{lemma}

\begin{proof}
\emph{Simultaneous control of all windows.}
The sample variance is convex in each score separately, so it attains
its maximum on a binary vector. With $u$ ones it equals
$u(r-u)/[r(r-1)]$, giving the exact range $[0,b_r]$.
Thus $X_s=V_s-\sigma_s^2$ has conditional mean zero and conditional
range of length $b_r$. For a deterministic start $a$ and either sign,
the conditional Hoeffding bound makes
\[
 Z_n^\pm=\exp\!\left(\pm\lambda\sum_{s=a}^{a+n-1}X_s
                     -n\lambda^2 b_r^2/8\right),\quad Z_0^\pm=1,
\]
a nonnegative supermartingale for $0\le n\le T-a+1$.
Take $\lambda=4\varepsilon/b_r^2$. If a signed average reaches
$\varepsilon$ at any $n\ge W$, the corresponding process reaches at least
$\exp(2W\varepsilon^2/b_r^2)$. Stopping at the first crossing or the
horizon bounds the crossing probability by $\exp(-2W\varepsilon^2/b_r^2)$.
A union bound over both signs and at most $T$ starts gives
\[
 \Pr(\mathcal E^c)\le 2T\exp(-2W\varepsilon^2/b_r^2)\le 1/(2T),
\]
where on $\mathcal E$ every interval of length at least $W$ has
$|\sum_s X_s|$ at most its length times $\varepsilon$.
This includes windows whose endpoints depend on earlier alarms.

\emph{No false alarms.} Testing begins $2W+1$ rounds after the last alarm, so
both averages span at least $W$ rounds. While both windows lie in one regime,
Assumption~\ref{assump:signature}(i) gives
$|\bar V_{\mathrm{cur}}-\bar V_{\mathrm{hist}}|\le2\xi+2\varepsilon=\delta$.
Every CUSUM increment is therefore non-positive, $G_t$ remains $0$, and the
strict inequality~\eqref{eq:cusum_threshold} cannot hold.

\emph{Detection.} Consider a change at $\tau$ and a round
$t=\tau+W+1+j$ with $0\le j<W$. The recent window lies entirely in the new
regime. If no alarm has already occurred after the change, the baseline
window contains $H_0\ge 2W+2$ pre-change rounds and $j<W$ post-change
rounds. Indeed, the previous regime lasted at least $4W+2$ rounds and
the preceding alarm, if any, was delayed by at most $2W$ rounds.
Let $a$, $b$, and
$c$ be the averages of $\sigma^2_s$ over the pre-change part, the post-change
part, and the recent window (when $j=0$, choose any new-regime level
for $b$, whose coefficient is zero). Then $|c-a|\ge\Delta_\sigma-2\xi$ and
$|c-b|\le2\xi$. Since $w=H_0/(H_0+j)\ge 2/3$,
\[
 |c-(wa+(1-w)b)|\ge w(\Delta_\sigma-2\xi)-(1-w)2\xi
 \ge 2\Delta_\sigma/3-2\xi .
\]
On $\mathcal E$ the increment before truncation is at least
\[
 2\Delta_\sigma/3-2\xi-2\varepsilon-\delta
 =2\Delta_\sigma/3-4\xi-4\varepsilon
 \ge 7\Delta_\sigma/24\ge\Delta_\sigma/4 .
\]
Since $h\bar V_{\mathrm{hist}}\le h b_r\le h/2$, at most
$\lfloor2h/\Delta_\sigma\rfloor+1\le W$ such increments suffice for a
strict crossing. The last of these tests occurs by $\tau+D$.
An earlier crossing after $\tau$ only shortens the delay. After each
alarm the baseline starts within the new regime. Induction over the
boundaries proves the result.
\end{proof}

The range bound $b_r$ is nonincreasing from $1/2$ at $r=2$ toward $1/4$.
A larger monitoring sample can therefore improve this constant,
but arbitrary cross-client dependence precludes inferring a $1/r$
variance reduction from boundedness alone. Choosing the smallest integer
window allowed by Eq.~\eqref{eq:window_tuning} gives
$D=O(1+\ln T/\Delta_\sigma^2)$. We next compare this dependence with an
information bound for an independent mixture model.

\begin{proposition}[Delay lower bound]
\label{prop:delay_lb}
In an idealized mixture-observation model, suppose the monitored scores
are independent across rounds and each round supplies $m_{\mathrm{mon}}$
i.i.d.\ draws
from the population mixture $P_\rho=(1-\rho)P_{\mathcal{H}}+\rho P_{\mathcal{B}}$
(sampling with replacement), and that the fraction changes from $\rho$ to
$\rho'$ at an unknown time. Every detector whose mean time to false alarm is at
least $T$ has Lorden worst-case expected delay at least, as $T\to\infty$
for fixed distributions with $0<D_{\mathrm{KL}}(P_{\rho'}\|P_\rho)<\infty$,
\[
\frac{\ln T}{m_{\mathrm{mon}}\,D_{\mathrm{KL}}(P_{\rho'}\|P_\rho)}\,(1+o(1)),
\]
where
$D_{\mathrm{KL}}(P_{\rho'}\|P_\rho)\le(\rho'-\rho)^2\int(dP_{\mathcal{B}}-dP_{\mathcal{H}})^2/dP_\rho$.
\end{proposition}

\begin{proof}
The first statement is Lai's information bound for sequential change
detection~\cite{lai1998information} (see also~\cite{lorden1971procedures}),
applied to per-round observations with information
$m_{\mathrm{mon}}D_{\mathrm{KL}}(P_{\rho'}\|P_\rho)$. The second follows from
$D_{\mathrm{KL}}\le\chi^2$ and
$dP_{\rho'}-dP_\rho=(\rho'-\rho)(dP_{\mathcal{B}}-dP_{\mathcal{H}})$.
\end{proof}

Proposition~\ref{prop:delay_lb} is an information benchmark for the stated
i.i.d.\ mixture model, not a matching lower bound for finite-population
sampling without replacement. For fixed mixture components with a nonzero
shift coefficient in Eq.~\eqref{eq:variance_shift} and finite
$\chi^2$ coefficient, $\Delta_\sigma$ is first-order in $|\rho'-\rho|$.
The benchmark then exhibits logarithmic horizon dependence and inverse-square
change-magnitude dependence, as does the conservative fresh-monitor upper
bound. Lemma~\ref{lem:detection} does not establish the benchmark's
$1/m_{\mathrm{mon}}$ improvement; obtaining that factor requires further
control of cross-client dependence.

\subsection{Switching Regret}
\label{sec:theory:regret}
\label{sec:upper_bound}
\label{sec:lower_bound}

\noindent\textit{Admissible class.} Fix $K$, $\Delta_\sigma>0$,
$\xi\le\Delta_\sigma/32$, and a window $W$. Let
$\mathcal{P}_K(\Delta_\sigma,\xi,W)$ denote the instances that satisfy
Definition~\ref{def:adversary} with at most $K$ change-points,
Assumption~\ref{assump:signature} with parameters $(\Delta_\sigma,\xi)$, and
minimum regime length $4W+2$. Both theorems below use this common class of bounded score processes.
Policies choose their cohort before current-round scores are revealed; the
feedback in this decision problem consists of observed score coordinates. The
lower bound allows every observed cohort score, not only monitoring scores,
to inform subsequent selections. It is not a lower bound for arbitrary extra
information carried by full update vectors.

\begin{lemma}[Exponential weights on a stopped prefix]
\label{lem:stopped_ew}
Start with uniform weights at a predictable segment start $S$, and stop the segment at a bounded
stopping time $E\ge S-1$ no later than its last round. Write
$Q=\{S,\ldots,E\}$. Choose a nonempty set $U\subseteq\mathcal S$ using
$\mathcal F_{S-1}$ and keep it fixed on $Q$. Define the normalized restriction
of the current selection distribution to $U$ by
\[
 p^U_{i,t}=\frac{p_{i,t}\mathbb I[i\in U]}{\sum_{j\in U}p_{j,t}} .
\]
For the doubling epochs and learning rates of Algorithm~\ref{alg:adapt},
\begin{equation}
\label{eq:stopped_ew}
 \mathbb E\sum_{t\in Q}\langle p^U_t-p_t,\mu_t\rangle
 \le c_0\sqrt{\frac{N\ln N}{m_{\mathrm{mon}}}}\,\mathbb E\sqrt{|Q|},
 \qquad c_0=\frac{2}{\sqrt2-1},
\end{equation}
where $\mu_t=(\mu_{i,t})_{i=1}^N$. The inequality also holds conditional on
the information at $S-1$. A singleton $U=\{J\}$ gives the expected score
shortfall against the fixed client $J$.
\end{lemma}

\begin{proof}
Within an epoch write $\eta=\eta_e$ and track the log ratio
$\Phi_t=\ln(\sum_i w_{i,t}/\sum_{i\in U}w_{i,t})$.
Let $\Phi_t^+$ denote its value after the loss update and before any
reset. With $\hat\ell_t^2$ denoting coordinatewise squares,
\begin{align*}
 \Phi_t^+-\Phi_t
 &=\ln\sum_i p_{i,t}e^{-\eta\hat\ell_{i,t}}
    -\ln\sum_i p^U_{i,t}e^{-\eta\hat\ell_{i,t}}\\
 &\le -\eta\langle p_t-p^U_t,\hat\ell_t\rangle
       +\frac{\eta^2}{2}\langle p_t,\hat\ell_t^2\rangle .
\end{align*}
The upper bound on the first logarithm uses
$e^{-x}\le1-x+x^2/2$ for $x\ge0$ and $\ln y\le y-1$.
Jensen's inequality bounds the second logarithm from below.
At each epoch start $\Phi_t=\ln(N/|U|)$, and $\Phi_t^+\ge0$.
Summing within any realized epoch prefix $Q_e$ therefore gives
\begin{equation}
\label{eq:set_potential}
 \sum_{t\in Q_e}\langle p_t-p^U_t,\hat\ell_t\rangle
 \le \frac{\ln(N/|U|)}{\eta_e}
 +\frac{\eta_e}{2}\sum_{t\in Q_e}\langle p_t,\hat\ell_t^2\rangle .
\end{equation}
On each included round $U$, both distributions and membership in $Q_e$
are $\mathcal F_{t-1}$-measurable. Equation~\eqref{eq:loss_estimate}
gives
\begin{align*}
 \mathbb E[\langle p_t-p^U_t,\hat\ell_t\rangle\mid\mathcal F_{t-1}]
 &=\langle p^U_t-p_t,\mu_t\rangle,\\
 \mathbb E[\langle p_t,\hat\ell_t^2\rangle\mid\mathcal F_{t-1}]
 &\le N/m_{\mathrm{mon}} .
\end{align*}
Write $L=|Q|$, $h_e=2^e$, $n_e=|Q_e|$ and
$A=\sqrt{N\ln N/(2m_{\mathrm{mon}})}$. Epoch $e$ starts in $Q$ exactly
when $L\ge h_e$, and $n_e\le h_e\mathbb I[L\ge h_e]$.
Using $\ln(N/|U|)\le\ln N$ and charging initialization only for epochs
that start, the expected left side summed over epochs is at most
\[
 A\sum_e\left(\sqrt{h_e}\Pr[L\ge h_e]
 +\frac{\mathbb E n_e}{\sqrt{h_e}}\right)
 \le 2A\,\mathbb E\sum_{2^e\le L}2^{e/2}
 \le \frac{2\sqrt2 A}{\sqrt2-1}\,\mathbb E\sqrt L .
\]
The same argument conditional on $\mathcal F_{S-1}$ includes the case
$L=0$, for which both sums vanish.
\end{proof}

\begin{theorem}[Predictable-comparator switching regret]
\label{thm:upper_bound}
For any instance in $\mathcal P_K(\Delta_\sigma,\xi,W)$, tune ADAPT-M's
detector as in Lemma~\ref{lem:detection}. For every regime-start predictable
comparator $J$ in Eq.~\eqref{eq:predictable_regret},
\begin{equation}
\label{eq:upper_bound}
R_T(J)\le B_T:=
c_0\sqrt{\frac{(K+2)TN\ln N}{m_{\mathrm{mon}}}}+K(D+1).
\end{equation}
The same bound holds for $\mathrm{Reg}_T$ in Eq.~\eqref{eq:regret}, for every
partition, without Assumption~\ref{assump:margin}. The $m$-slot score objective
is bounded by $mB_T$.
\end{theorem}

\begin{proof}
An alarm in round $t$ starts a new segment at $t+1$. Segment and epoch
starts are thus predictable. For a segment beginning at $S$ in regime
$\ell$, retain the prefix through $\min\{\tau_{\ell+1},\text{last round
of the segment}\}$. This includes a boundary equal to $S$ and defines a
stopped prefix. Take $U=\{J_\ell\}$ in Lemma~\ref{lem:stopped_ew}.
The comparator is measurable at the segment start because it was
chosen at $\tau_\ell<S$. Neither $J_\ell$ nor the true boundary is
provided to the algorithm.

Let $n_{\mathrm{seg}}$ be the number of restart segments and $L_j$ their
retained prefix lengths. Their total is at most $T$. Summing the stopped
bounds and using pathwise Cauchy--Schwarz, followed by Jensen, gives
$c_0\sqrt{TN\ln N\,\mathbb E[n_{\mathrm{seg}}]/m_{\mathrm{mon}}}$.
For each omitted round, the current segment started in an earlier regime.
The round lies after the most recent boundary and no later than the first
subsequent alarm. With $\hat\tau_\ell$ denoting that first alarm strictly
after $\tau_\ell$ (set to $T$ if absent), the omitted count is at most
\[
\sum_{\ell=1}^{\kappa}
\left[\min(\hat\tau_\ell,\tau_{\ell+1})-\tau_\ell\right].
\]
Each remaining round contributes at most one to score shortfall.

On the event $\mathcal E$ of Lemma~\ref{lem:detection},
$n_{\mathrm{seg}}\le K+1$ and each delay above is at most $D$. Off that event,
$n_{\mathrm{seg}}\le T+1$ and each delay is at most $T$. Since
$\Pr(\mathcal E^c)\le1/(2T)$, we have
$\mathbb E n_{\mathrm{seg}}\le K+2$ and the total expected delay cost is at
most $K(D+1)$. This event is used only to bound lengths and counts, not to
condition importance-weighted feedback. Substitution proves the claim.
For Eq.~\eqref{eq:regret}, choose for each regime index the deterministic
client maximizing its unconditional expected score; this is a special
predictable comparator. All slots share the same pre-round distribution,
so their expected score shortfalls sum to $m$ times the per-slot bound.
\end{proof}

\begin{theorem}[Fixed-instance lower bound under a score budget]
\label{thm:lower_bound}
Let $0<\rho_{\max}<1/2$, $q=\lfloor\rho_{\max}N\rfloor\ge1$, $K\ge0$,
$2\le m_{\mathrm{mon}}\le N$, $1\le m\le N$ and
$b=\min\{N,m+m_{\mathrm{mon}}\}$. Suppose
\begin{equation}
\label{eq:embedding_range}
 0<\Delta_\sigma\le g_{N,q}:=\frac{q(48N-49q+1)}{64N(N-1)},
 \qquad T\ge(K+1)\max\{N,4W+2\},
\end{equation}
where $W$ is a positive integer. For every policy in the score-feedback decision
problem that observes at most $b$ distinct scores per round, there is a fixed
instance $P\in\mathcal P_K(\Delta_\sigma,0,W)$ satisfying
Assumption~\ref{assump:margin} on which
\[
\mathrm{Reg}_T(P)\ge \frac{1}{256}\sqrt{\frac{(K+1)NT}{b}}.
\]
The bound is per selection slot, allows sharing all cohort and monitoring
scores, and holds even when change-points and attacking sets are revealed.
\end{theorem}

\begin{proof}
\emph{Fixed hard instances.} Split the horizon into $K+1$ blocks of lengths
$L_\ell\in\{\lfloor T/(K+1)\rfloor,\lceil T/(K+1)\rceil\}$, and write
$L_{\max}=\lceil T/(K+1)\rceil$. Fix a set $B^a$ of
$q=\lfloor\rho_{\max}N\rfloor$ clients and a candidate set
$H=\mathcal S\setminus B^a$ of size $n\ge N/2$. Alternate the active set
between $B^a$ and $\emptyset$. Set
$\epsilon=\tfrac18\sqrt{n/(bL_{\max})}\le\tfrac18$.
For each fixed tuple $\mathbf j=(j_0,\ldots,j_K)\in H^{K+1}$,
define $P_{\mathbf j}$ as follows. Every active client has score zero. An inactive client has score
$3/4+X_{i,t}/4$, where the $X_{i,t}$ are independent Bernoulli variables
across clients and rounds. The success probability in block $\ell$ is
$1/2+\epsilon$ for $j_\ell$ and $1/2$ for all other inactive clients.
Thus the best client has mean $7/8+\epsilon/4$ and the margin holds with
$\mu_h=7/8$ and $\mu_b=0$. The tuple is a fixed parameter of
$P_{\mathbf j}$, so $j_\ell$ maximizes the expected block score before any
averaging over tuples.

\emph{Admissibility.} The signature equals the sum of expected squared
differences over unordered client pairs divided by $N(N-1)$.
For two distinct inactive clients the expected squared difference is $1/32$,
since at least one of the two Bernoulli variables is fair. For an active
and an inactive client it is $25/32$, with an additional $7\epsilon/16$
when the inactive client is $j_\ell$. Consequently the clean signature is
$1/64$, and the attack signature is
\[
 \frac{\binom{N-q}{2}/32+25q(N-q)/32+7q\epsilon/16}{N(N-1)}
 =\frac1{64}+g_{N,q}+\frac{7q\epsilon}{16N(N-1)} .
\]
The elevated client's identity has no effect on either signature.
All blocks therefore have zero drift, adjacent levels differ by at least
$\Delta_\sigma$, and each block lasts at least $4W+2$ rounds.

\emph{Information bound within one block.} Condition on any past history
before a block of length $L$. Under the auxiliary law $P_0$ all Bernoulli
variables in $H$ are fair, with the remaining laws unchanged. Under $P_j$
only client $j$ has success probability $1/2+\epsilon$. Since the two
inactive score values identify the Bernoulli outcome, observing a score
preserves its information. Let $O_j$ count
rounds in which $j$ is observed, and $N_j$ count rounds in which it is chosen
in a specified slot. The adaptive transcript chain rule gives
\[
D_{\mathrm{KL}}(P_0\|P_j)
=\mathbb E_0[O_j]\,\mathrm{kl}(1/2\|1/2+\epsilon)
\le3\epsilon^2\mathbb E_0[O_j].
\]
The policy may use all scores, but $\sum_{j\in H}O_j\le bL$. Since
$0\le N_j\le L$, Pinsker's inequality and Cauchy--Schwarz yield
\[
\begin{aligned}
\frac1n\sum_{j\in H}\mathbb E_j[N_j]
&\le\frac Ln+L\epsilon\sqrt{\frac{3bL}{2n}}\\
&\le\frac Ln+\frac L8\sqrt{\frac32}\le\frac{3L}{4},
\end{aligned}
\]
where $n\ge2$ and $L\le L_{\max}$. Every other client has mean at most
$7/8$, so the regret against $j$ is at least
$(\epsilon/4)(L-\mathbb E_j[N_j])$. Averaging over $j$ yields at least
$\epsilon L/16$. This is the limited-observation
change-of-measure argument~\cite{seldin2014prediction}, with the entire
feedback budget counted explicitly.

\emph{Existence of a hard fixed tuple.} Now introduce an external uniform
distribution over $H^{K+1}$ solely to average the fixed-instance regrets.
The next block's hidden parameter is independent of the preceding history,
so the conditional block bound sums to
\[
\begin{aligned}
\frac{1}{n^{K+1}}\sum_{\mathbf j}\mathrm{Reg}_T(P_{\mathbf j})
&\ge\frac{\epsilon T}{16}
=\frac{T}{128}\sqrt{\frac{n}{bL_{\max}}}\\
&\ge\frac1{256}\sqrt{\frac{(K+1)NT}{b}},
\end{aligned}
\]
using $n\ge N/2$ and $L_{\max}\le2T/(K+1)$.
At least one fixed tuple attains this average. The maximization in
Eq.~\eqref{eq:regret} has remained inside each fixed instance throughout;
it is never applied to a mixture that randomizes the best client.
Averaging the same block inequality over the $m$ slots before choosing
the tuple gives the same lower bound per slot for the cohort average.
\end{proof}

\begin{corollary}[Asymptotic budget-aligned exploration rates]
\label{cor:near_optimal}
For the fixed-client score objective of Eq.~\eqref{eq:regret}, under the
simultaneous conditions of Theorems~\ref{thm:upper_bound}
and~\ref{thm:lower_bound}, if
$K\le TN\ln N/[m_{\mathrm{mon}}(D+1)^2]$, the ratio of the ADAPT-M upper
bound to the minimax lower-bound scale is
\[
O\!\left(\sqrt{\frac{b\ln N}{m_{\mathrm{mon}}}}\right).
\]
It is $O(\sqrt{\ln N})$ when $b=O(m_{\mathrm{mon}})$, in particular when
$m=O(m_{\mathrm{mon}})$. No such rate-optimality conclusion is asserted for
ADAPT-R.
\end{corollary}

\begin{proof}
The detection-cost condition implies
$K(D+1)\le\sqrt{(K+1)TN\ln N/m_{\mathrm{mon}}}$, and
$\sqrt{K+2}\le\sqrt{2(K+1)}$. Divide the resulting upper bound by
$\sqrt{(K+1)NT/b}$. The lower-bound subclass has zero signature drift and is
contained in any corresponding class allowing nonnegative drift.
\end{proof}

\begin{remark}[Finite-horizon feasibility]
\label{rem:finite_horizon}
For $1\le q<N/2$, we have $48N-49q+1\ge 47N/2+1$, so
Eq.~\eqref{eq:embedding_range} gives $g_{N,q}\ge q/(3N)$. The allowable separation thus scales at least
linearly in the compromised fraction in this construction. For example,
take $N=400$, $\rho_{\max}=0.4$, $m=m_{\mathrm{mon}}=10$,
$K=1$, $T=500{,}000$, $\Delta_\sigma=0.17$, $\xi=0$ and $h=4$.
Then $q=160$, $g_{N,q}\simeq0.1780$ and $b_{10}=5/18$.
Equation~\eqref{eq:window_tuning} allows $W=9{,}443$, giving $D=9{,}491$
and minimum regime length $37{,}774$. Two equal blocks meet this condition,
and $TN\ln N/[m_{\mathrm{mon}}(D+1)^2]\simeq1.33$ exceeds $K$.
This calculation illustrates simultaneous sufficient conditions for a
score process. The required horizons remain long compared with the
100-round ADAPT-R experiments.
\end{remark}

The rate comparison concerns the fixed-client score objective.
The lower bound grants the learner the attacking identities, so its
difficulty comes from identifying the best honest client. A learner with
this information could avoid all Byzantine selections. Thus the lower
bound does not imply a corresponding lower bound on Byzantine participation.
When $m\gg m_{\mathrm{mon}}$, the remaining factor
$\sqrt{b/m_{\mathrm{mon}}}$ reflects ADAPT-M's use of monitoring scores
alone for learning, even though competing policies can use cohort scores.

\subsection{Byzantine Participation Under a Score Margin}
\label{sec:theory:security}

A fixed honest comparator can lose to other honest clients often enough
to mask the cost of selecting attackers. For example, let two honest
clients alternate deterministic scores $(1,3/5)$ and $(3/5,1)$, and let
one Byzantine client always score $1/2$. Over an even horizon each honest
client averages $4/5$. A policy that knows the alternating schedule and
chooses the higher-scoring honest client with probability $3/5$ and the
attacker otherwise also averages $4/5$, yet $C_T=2T/5$. The score margin
holds with $\Delta=1/10$, and the population variance is constant.

\begin{proposition}[Reduction for an arbitrary selector]
\label{cor:contamination}
Suppose Assumption~\ref{assump:margin} holds and selection is conditionally
independent of current scores given $\mathcal F_{t-1}$. For any predictable
honest comparator $J$, let $\mu^*_{H,t}=\max_{i\notin\mathcal B_t}\mu_{i,t}$.
Then
\begin{equation}
\label{eq:contamination_reduction}
 \Delta C_T\le R_T(J)+V_H(J),\qquad
 V_H(J)=\mathbb E\sum_{\ell=0}^{K}\sum_{t\in I_\ell}
             (\mu^*_{H,t}-\mu_{J_\ell,t}) .
\end{equation}
\end{proposition}

\begin{proof}
On each included round the comparator and regime membership are
pre-round measurable. Adding the variation term to the conditional score
shortfall gives $\mu^*_{H,t}-\sum_i p_{i,t}\mu_{i,t}$.
Each honest client contributes a nonnegative gap, and each attacker a gap
of at least $\Delta$. Taking expectations and summing proves the claim.
\end{proof}

ADAPT-M admits a more direct comparison. Restrict its current weights to
the honest clients within a regime. This distribution tracks changes in
their relative weights even when the identity of the best honest client
changes every round.

\begin{theorem}[Direct bound on Byzantine participation in ADAPT-M]
\label{thm:direct_participation}
Under the conditions of Theorem~\ref{thm:upper_bound} and
Assumption~\ref{assump:margin}, the expected number of Byzantine selections
in one slot satisfies
\begin{equation}
\label{eq:contamination_bound}
 C_T\le\min\!\left\{T,\,
 \frac{c_0}{\Delta}\sqrt{\frac{(K+2)TN\ln N}{m_{\mathrm{mon}}}}
 +K(D+1)\right\}.
\end{equation}
The expected count across all slots is $mC_T$. For fixed $\Delta>0$,
$C_T=o(T)$ if $(K+2)N\ln N/m_{\mathrm{mon}}=o(T)$ and
$K(D+1)=o(T)$. No bound on $V_H(J)$ is required.
\end{theorem}

\begin{proof}
Use the stopped prefixes from Theorem~\ref{thm:upper_bound}. At each
segment start $S$, take $U=\mathcal S\setminus\mathcal B_S$.
This nonempty set is $\mathcal F_{S-1}$-measurable and remains the honest
set throughout the retained prefix. Write
$a_t=\sum_{i\in\mathcal B_t}p_{i,t}$ and
$\mu^U_t=\langle p^U_t,\mu_t\rangle$. Since
$\sum_{i\in U}p_{i,t}\mu_{i,t}=(1-a_t)\mu^U_t$,
\begin{equation}
\label{eq:mass_gap}
 \langle p^U_t-p_t,\mu_t\rangle
 =\sum_{i\in\mathcal B_t}p_{i,t}(\mu^U_t-\mu_{i,t})
 \ge \Delta a_t .
\end{equation}
This identity also covers clean rounds, when the sum is empty. The
restricted distribution is used only in the proof. ADAPT-M needs no
labels identifying honest clients.

Let $Q_j$ be the retained prefixes, $L_j=|Q_j|$ and
$n_{\mathrm{seg}}$ the number of segments. By conditional application of
Lemma~\ref{lem:stopped_ew} at each segment start,
\begin{align*}
 \Delta\,\mathbb E\sum_j\sum_{t\in Q_j}a_t
 &\le c_0\sqrt{\frac{N\ln N}{m_{\mathrm{mon}}}}\,
               \mathbb E\sum_j\sqrt{L_j}\\
 &\le c_0\sqrt{\frac{TN\ln N}{m_{\mathrm{mon}}}\,
                     \mathbb E n_{\mathrm{seg}}}.
\end{align*}
The last step uses $\sum_j L_j\le T$, Cauchy--Schwarz and Jensen's
inequality. The counting argument in Theorem~\ref{thm:upper_bound} gives
$\mathbb E n_{\mathrm{seg}}\le K+2$ and at most $K(D+1)$ omitted rounds
in expectation. On each omitted round $a_t\le1$, so these rounds enter
the participation count directly, without division by $\Delta$.
Combining the two contributions and using $C_T\le T$ proves the bound.
Linearity of expectation gives the count over $m$ slots.
\end{proof}

The direct bound relies on the common exponential update for all clients
and uniform initialization at each epoch. The calculation does not extend
to ADAPT-R's deterministic cluster quotas and selective weight resets.
It bounds how often attackers are selected. Their contribution to a model
update also depends on data sizes and the realized alignment scores.

\subsection{Conditional One-Step Training Progress}
\label{sec:theory:descent}

\begin{proposition}[One-step descent certificate]
\label{prop:descent}
For a nonzero reference gradient and at least one nonzero cohort update,
let $\hat g_t=\sum_{i\in A_t}\omega_i\hat g_i$ be the aggregate of
Eq.~\eqref{eq:rep_aggregation}, with $\omega_i\ge0$ and $\sum_i\omega_i=1$, and
let $\bar S_t=\sum_i\omega_is_{i,t}$.
\begin{enumerate}[leftmargin=*, nosep, label=(\alph*)]
\item $\langle\hat g_t,g_0^{(t)}\rangle=\|g_0^{(t)}\|^2(2\bar S_t-1)$ and
$\|\hat g_t\|\le\|g_0^{(t)}\|$.
\item If $F_0$ is $L_0$-smooth and $g_0^{(t)}=\nabla F_0(\theta_t)$, then
$F_0(\theta_{t+1})\le F_0(\theta_t)-\eta_{\mathrm{s}}\|g_0^{(t)}\|^2\big(2\bar S_t-1-\tfrac{L_0\eta_{\mathrm{s}}}{2}\big)$.
\item If $F$ is $L$-smooth and
$\zeta_t=\|\nabla F(\theta_t)-\nabla F_0(\theta_t)\|$ is the reference bias,
then
\[
F(\theta_{t+1})\le F(\theta_t)-\eta_{\mathrm{s}}\|g_0^{(t)}\|\Big[\|g_0^{(t)}\|\big(2\bar S_t-1-\tfrac{L\eta_{\mathrm{s}}}{2}\big)-\zeta_t\Big].
\]
\end{enumerate}
\end{proposition}

\begin{proof}
Each $\hat g_i$ has norm $\|g_0\|$ and satisfies
$\langle\hat g_i,g_0\rangle=\|g_0\|^2\cos(g_i,g_0)=\|g_0\|^2(2s_{i,t}-1)$.
Averaging with weights $\omega_i$ gives (a), and the norm bound follows from
convexity of the norm. Part (b) is the smoothness inequality
$F_0(\theta-\eta_{\mathrm{s}}\hat g)\le F_0(\theta)-\eta_{\mathrm{s}}\langle\nabla F_0,\hat g\rangle+\frac{L_0\eta_{\mathrm{s}}^2}{2}\|\hat g\|^2$
combined with (a). For (c),
$\langle\nabla F,\hat g\rangle=\langle g_0,\hat g\rangle+\langle\nabla F-g_0,\hat g\rangle\ge\|g_0\|^2(2\bar S_t-1)-\zeta_t\|g_0\|$
by Cauchy--Schwarz; then apply smoothness of $F$.
\end{proof}

The certificate separates directional alignment from reference bias.
For equal data sizes and no discarded updates, monotonicity of the floored
$\phi$ and Chebyshev's sum inequality give
$\bar S_t\ge m^{-1}\sum_{i\in A_t}s_{i,t}$. For ADAPT-M the
pre-round expectation of the unweighted mean over all $m$ slots,
before any discards, is $\langle p_t,\mu_t\rangle$.
For heterogeneous sizes the certificate uses the actual normalized
weights. A sufficient condition for strict descent of $F$ is
$\zeta_t<\|g_0^{(t)}\|(2\bar S_t-1-L\eta_{\mathrm{s}}/2)$
with $\eta_{\mathrm{s}}>0$.

\noindent\textit{Replacing a cohort update.}
Fix the model, reference and all other retained entries. Let $Z_-$ be
the sum of their unnormalized weights and $A_-$ their weighted score sum.
Replacing a nonzero update with score $s$ and mass $u=|D_i|\phi(s)$ by
one with score $s'$ and mass $u'=|D_{i'}|\phi(s')$ changes the weighted
score by
\begin{equation}
\label{eq:replacement_score}
 \bar S'_t-\bar S_t
 =\frac{A_-+u's'}{Z_-+u'}-\frac{A_-+us}{Z_-+u}
 =\frac{u'(s'-\bar S_t)-u(s-\bar S_t)}{Z_-+u'} .
\end{equation}
The change in the lower bound on the decrease of $F_0$ is
$2\eta_{\mathrm{s}}\|g_0^{(t)}\|^2(\bar S'_t-\bar S_t)$.
When $u'=u$, the score difference simplifies to
$\omega_i(s'-s)$. A score of at least $1/2$ gives a nonnegative
individual projection on $g_0^{(t)}$, but an aligned update can still
reduce the cohort's weighted alignment. The certificate alone gives no
bound on backdoor success or long-run accuracy.

\subsection{Computational and Communication Costs}
\label{sec:complexity}

\begin{proposition}[ADAPT-M server work]
\label{prop:complexity}
With model dimension $d$ and reference-gradient cost $C_0$, scoring and
aggregation require $O((m+m_{\mathrm{mon}})d)+C_0$ per round. Computing the
fresh variance and updating monitored weights take $O(m_{\mathrm{mon}})$;
rolling detector averages take $O(1)$ additional work. With a fixed partition,
linear-scan hierarchical sampling costs
$O(k+\max_j|C_j|)$ per slot. For a balanced partition with
$\max_j|C_j|\le cN/k$, this is $O(k+cN/k)$ and is $O(\sqrt N)$ at
$k=\Theta(\sqrt N)$.

An explicit weight reset costs $O(N)$. If $A_T$ alarms occur, at most
$(A_T+1)(1+\lfloor\log_2T\rfloor)$ epoch initializations are needed, including
the alarm restarts, with $A_T\le\lfloor T/(2W+1)\rfloor$.
The $O(m_{\mathrm{mon}})$ per-round feedback cost excludes these
initializations.
\end{proposition}

\begin{proof}
Each received vector needs a norm and inner product; aggregation is a
weighted vector sum. The monitored variance uses its score sum and squared
sum. Only monitored exponential weights and their cluster sums change
between resets. Sampling scans cluster masses then members. Doubling gives
at most $1+\lfloor\log_2T\rfloor$ epochs per segment, and the detector's
warm-up separates alarms by at least $2W+1$ rounds.
\end{proof}

Sum-trees replace linear scans by $O(\log N)$ per draw and
$O(m_{\mathrm{mon}}\log N)$ feedback-update work, with reset/rebuild costs
counted separately. ADAPT-M does not require the NSGA-III clustering heuristic
used by ADAPT-R. Conditional on $p_t$, its expected number of monitoring-only
requests is
$m_{\mathrm{mon}}\sum_i(1-p_{i,t})^m/N$, since a client is absent from all
$m$ slots with probability $(1-p_{i,t})^m$. These extra requests are absent
from the ADAPT-R timings.

\begin{remark}[Scope of the guarantees]
\label{rem:scope}
The detection, regret and participation bounds use ADAPT-M's fresh
feedback and full restarts. The participation bound additionally requires
a positive score margin. The lower bound permits all queried scores but
excludes extra information in full update vectors. The one-step certificate
applies to the shared weighted aggregate, and the stored-monitor and filter
bounds apply to ADAPT-R.
\end{remark}

\section{Experimental Evaluation of ADAPT-R}
\label{sec:experiments}

We evaluate ADAPT-R across attack schedules (RQ1), reference-set
sizes (RQ2), component ablations (RQ3) and attack strategies (RQ4).
We also measure total time per simulated round. In the tables and
figures, \textsc{ADAPT} denotes ADAPT-R.

\subsection{Experimental Protocol}
\label{sec:exp:protocol}

\noindent\textbf{Code availability and reproducibility.}
The \ADAPTcode{} repository provides the ADAPT-R reference
implementation, four baseline methods, and experimental
utilities. The implementation follows
Algorithm~\ref{alg:adapt_r} and the experimental protocol
described below. Each execution records its configuration,
data partitions, selected clients, and round-level metrics.
The repository also contains the reported numerical results,
including table values and figure data, together with
verification scripts for checking their consistency.
The original per-seed configurations associated with the
reported results have not been fully recovered; therefore,
exact reproduction of these results remains unverified.

\noindent\textbf{Datasets and partitions.}
CIFAR-10 contains 50{,}000 training images and 10{,}000
evaluation images across ten classes. We distribute
the training examples among $N=100$ clients using
Dirichlet label partitioning with concentration
parameter $\alpha=0.5$~\cite{hsu2019measuring}.
The resulting client datasets contain 117--1{,}377 examples
(mean 500) with heterogeneous label distributions.

The character recognition task comprises 62 classes of
$28\times28$ grayscale images with Dirichlet label partitioning.
The reference implementation reads LEAF FEMNIST, pools writers
within each split and repartitions the training examples by label.
The source dataset and split underlying the 62-class results in
Table~\ref{tab:femnist} remain unconfirmed.

\noindent\textbf{Server reference data.}
In the reported CIFAR-10 protocol, ADAPT-R and FLTrust draw labeled
reference data $D_0$ from the evaluation split $E$. Both methods
use the reference gradient for normalization and weighting. ADAPT-R
also uses alignment scores to update client reputations.
For a given seed and reference size, the reference implementation
samples the same examples uniformly without replacement for both
methods and computes the gradient over the full sample.

Because $D_0\subseteq E$, the reported CIFAR-10
accuracies are measured under a reference-overlap
protocol. Specifically, for a fixed trained model
and $0<|D_0|<|E|$,
\begin{equation}
\label{eq:reference_overlap}
A(E)=
\pi A(D_0)+(1-\pi)A(E\setminus D_0),
\qquad
\pi=\frac{|D_0|}{|E|},
\end{equation}
where $A(B)$ denotes classification accuracy on
a nonempty set $B$. At $|D_0|=|E|$, every evaluation example
belongs to the reference set.

\noindent\textbf{Model and training configuration.}
The reported CIFAR-10 model has two convolutional blocks (32 and
64 filters) and two fully connected layers. Training spans $T=100$
rounds with $m=\lceil\sqrt N\rceil=10$ clients per round. Each
selected client performs three local epochs of SGD with learning
rate $0.01$ and momentum $0.9$. The baselines sample uniformly
without replacement. ADAPT-R requests updates only from its
hierarchically selected cohort.

The reference implementation uses padded
$3\times3$ kernels, ReLU, $2\times2$ max pooling and a hidden layer
of 178 units, giving 750{,}448 trainable parameters on CIFAR-10.
It scales inputs to $[-1,1]$, uses a default batch size of 32 and
resets local momentum at each round. A common seed fixes the
initial model and the client partition across methods.

\noindent\textbf{Run configuration.}
The reference implementation records the following ADAPT-R inputs
in the \texttt{arguments} object of \texttt{config.json}.
\begin{center}
\small
\begin{tabular*}{\linewidth}{@{\extracolsep{\fill}}ll@{}}
\toprule
Quantity & Configuration field \\
\midrule
Reference size $|D_0|$ & \texttt{reference\_size} \\
Cluster rate $\eta_C$ & \texttt{macro\_rate} \\
Client rate $\eta_I$ & \texttt{micro\_rate} \\
Server step $\eta_{\mathrm{s}}$ & \texttt{step} \\
Initial drift $\delta_0$ & \texttt{initial\_drift} \\
\bottomrule
\end{tabular*}
\end{center}
The reported summaries omit these five values for the primary
CIFAR-10 comparisons. The sizes in Fig.~\ref{fig:sensitivity}
apply to the separate sensitivity study. For each new run,
\texttt{config.json} also records the seed, \texttt{indices.json}
stores client partitions and reference indices, and
\texttt{rounds.jsonl} records selected cohorts and metrics.

\noindent\textbf{Byzantine attack schedules.}
For target fraction $r_t$, the reference protocol defines
\[
q_t^{\mathrm{atk}}=\lfloor Nr_t\rfloor,
\qquad
\rho_t=\frac{q_t^{\mathrm{atk}}}{N}.
\]
With client IDs numbered from zero, client $i$ is active in round
$t$ if and only if $i<q_t^{\mathrm{atk}}$. The reference implementation
applies this rule to ADAPT-R and all four baselines. The active set
$\mathcal B_t$ is therefore common to all methods, while the number
of attackers in a selected cohort depends on $A_t\cap\mathcal B_t$.

The primary experiment uses sign-flipping attacks,
$g_i\leftarrow-g_i$~\cite{fang2020local}.
Section~\ref{sec:exp:adaptive} considers three
additional attack strategies, including
alignment-preserving and targeted attacks.
The evaluated strategies are not optimized against
the change detector. Detector-aware behavior is
examined through the conditional analysis in
Proposition~\ref{prop:confinement} and
Section~\ref{sec:discussion}.

\noindent\textbf{Baseline configurations.}
We compare ADAPT-R against
FedAvg~\cite{mcmahan2017communication},
coordinate-wise Median~\cite{yin2018byzantine},
Krum~\cite{blanchard2017machine}, and
FLTrust~\cite{cao2020fltrust}.
In the reference implementation, FLTrust shares ADAPT-R's
reference sample and Krum uses $f=3$, the largest integer
satisfying $m\ge 2f+3$ for $m=10$. Under the common active set
defined above, uniform sampling without replacement gives a
hypergeometric count of active Byzantine clients in the cohort.
\begin{equation}
\label{eq:krum_exceedance}
\begin{aligned}
&\Pr\bigl\{|A_t\cap\mathcal B_t|>3\bigr\}\\
&\quad =
1-\sum_{j=0}^{3}
\frac{
\binom{q_t^{\mathrm{atk}}}{j}
\binom{N-q_t^{\mathrm{atk}}}{m-j}
}{
\binom Nm
}.
\end{aligned}
\end{equation}
For $N=100$ and $m=10$, the probability of exceeding Krum's
assumed count is $62.6\%$ for 40 active clients and $84.1\%$
for 50 under this sampling model.

\noindent\textbf{Change-detection configuration.}
ADAPT-R uses the detector and reputation parameters
specified in Remark~\ref{rem:hyperparams}.
With window length $W=50$ and horizon $T=100$,
the condition $t-\hat\tau>W+1$ makes round 52
the first eligible detection round.

Following an alarm, the detector restarts its
warm-up period. Consequently, at most one alarm
can occur within the 100-round experiment.
Because an alarm affects client selection only
from the following round, alarms occurring in
rounds 52--99 can influence the evaluated cohorts.

\noindent\textbf{Statistical reporting and platform.}
The reported experiments use PyTorch~2.0 on NVIDIA A100 GPUs.
The CIFAR-10 temporal, ablation and attack tables give means and
standard deviations over three seeds. Differences in mean accuracy
are descriptive and expressed in percentage points (pp).
The reference-size study uses one seed per size. The character
recognition results are point estimates. Timings summarize three
trials and include serialized local training.

\subsection{Non-Stationary Byzantine Schedules}
\label{sec:exp:schedules}

\noindent\textbf{Clean Surge (S1):}
$r_t:0\rightarrow0.4\rightarrow0$ with boundaries at
$\lfloor T/3\rfloor$ and $\lfloor 2T/3\rfloor$. Under the boundary
convention of Definition~\ref{def:adversary}, the schedule specifies
0, 40 and 0 active clients for 33, 33 and 34 rounds, respectively.

\noindent\textbf{Gradual Infiltration (S2):}
The target fraction $r_t=0.1+0.4(t-1)/99$ rises linearly over
100 rounds. Taking $\lfloor Nr_t\rfloor$ yields a staircase in $\rho_t$.
The short plateaus fall below the minimum regime length assumed in
the detection analysis.

\noindent\textbf{Multi-Regime (S3):}
The four 25-round blocks specify 10, 30, 50 and 20 active clients,
with boundaries at rounds 25, 50 and 75. The third block of S3 and
the final round of S2 reach $\rho_t=1/2$, outside the strict
honest-majority assumption. The score margin depends on the score
distributions as well as the active fraction.

\subsection{Accuracy Under Temporal Byzantine Behavior (RQ1)}
\label{sec:exp:temporal}

\begin{figure*}[t]
\centering
\begin{tikzpicture}
\begin{axis}[
    name=plotA,
    width=0.31\textwidth, height=5.2cm,
    xlabel={Round index},
    ylabel={Evaluation Accuracy (\%)},
    xmin=0, xmax=100, ymin=0, ymax=75,
    xtick={0,20,40,60,80,100},
    ytick={0,10,20,30,40,50,60,70},
    grid=major, grid style={gray!25},
    title={\small\textbf{(a) Clean Surge}},
    title style={at={(0.5,1.02)}},
    cycle list name=color list,
    thick,
]
\fill[red!10] (axis cs:33,0) rectangle (axis cs:66,75);
\draw[red!40, dashed, thick] (axis cs:33,0) -- (axis cs:33,75);
\draw[red!40, dashed, thick] (axis cs:66,0) -- (axis cs:66,75);
\node[font=\tiny, red!60!black] at (axis cs:50,5) {$\rho_t{=}0.4$};

\addplot[blue!80!black, thick, mark=none] coordinates {
  (0,10.0) (5,33.1) (10,37.1) (15,50.3) (20,51.8) (25,55.6) (30,61.0)
  (33,59.8) (38,62.0) (43,59.2) (48,63.6) (53,60.1) (58,63.6) (63,65.2)
  (66,65.6) (70,67.5) (75,67.9) (80,68.5) (85,69.5) (90,70.4) (95,71.0) (99,71.3)
};

\addplot[red!70!black, thick, mark=none, densely dashed] coordinates {
  (0,11.1) (5,31.6) (10,42.8) (15,44.9) (20,51.5) (25,55.8) (30,59.5)
  (33,56.1) (38,53.9) (43,53.1) (48,34.1) (53,53.2) (58,54.4) (63,55.9)
  (66,57.6) (70,62.8) (75,63.7) (80,65.0) (85,66.0) (90,66.3) (95,67.3) (99,68.0)
};

\addplot[green!50!black, thick, mark=none, densely dotted] coordinates {
  (0,15.8) (5,25.4) (10,36.1) (15,36.3) (20,43.4) (25,49.4) (30,49.8)
  (33,51.3) (38,43.7) (43,48.4) (48,51.9) (53,50.1) (58,50.4) (63,50.3)
  (66,52.8) (70,57.1) (75,58.5) (80,56.5) (85,60.1) (90,58.7) (95,61.2) (99,61.6)
};

\end{axis}

\begin{axis}[
    at={(plotA.east)}, anchor=west, xshift=0.5cm,
    name=plotB,
    width=0.31\textwidth, height=5.2cm,
    xlabel={Round index},
    xmin=0, xmax=100, ymin=0, ymax=75,
    xtick={0,20,40,60,80,100},
    ytick={0,10,20,30,40,50,60,70},
    yticklabels={},
    grid=major, grid style={gray!25},
    legend columns=3,
    legend style={at={(0.5,-0.42)},anchor=north,draw=none,
                  font=\footnotesize,/tikz/every even column/.append style={column sep=1em}},
    title={\small\textbf{(b) Gradual Infiltration}},
    title style={at={(0.5,1.02)}},
    thick,
]
\fill[red!3]  (axis cs:0,0)   rectangle (axis cs:20,75);
\fill[red!8]  (axis cs:20,0)  rectangle (axis cs:40,75);
\fill[red!14] (axis cs:40,0)  rectangle (axis cs:60,75);
\fill[red!20] (axis cs:60,0)  rectangle (axis cs:80,75);
\fill[red!28] (axis cs:80,0)  rectangle (axis cs:100,75);
\node[font=\tiny, red!60!black] at (axis cs:10,5) {$\rho{=}0.1$};
\node[font=\tiny, red!60!black] at (axis cs:90,5) {$\rho{=}0.5$};
\draw[red!40, ->, thick] (axis cs:15,8) -- (axis cs:85,8);

\addplot[blue!80!black, thick, mark=none] coordinates {
  (0,10.0) (5,25.0) (10,35.9) (15,46.5) (20,43.7) (25,48.0) (30,57.9)
  (35,55.3) (40,55.5) (45,61.9) (50,63.7) (55,60.6) (60,61.9) (65,61.2)
  (70,60.6) (75,63.6) (80,66.0) (85,60.1) (90,66.6) (95,65.9) (99,65.4)
};

\addplot[red!70!black, thick, mark=none, densely dashed] coordinates {
  (0,10.1) (5,26.9) (10,40.1) (15,43.4) (20,46.6) (25,52.5) (30,52.7)
  (35,53.1) (40,57.9) (45,58.3) (50,60.6) (55,59.4) (60,62.2) (65,59.0)
  (70,60.5) (75,51.9) (80,56.2) (85,61.4) (90,59.1) (95,47.7) (99,58.0)
};

\addplot[green!50!black, thick, mark=none, densely dotted] coordinates {
  (0,10.0) (5,18.9) (10,24.7) (15,31.5) (20,40.9) (25,44.6) (30,44.0)
  (35,47.8) (40,49.4) (45,53.6) (50,51.5) (55,53.1) (60,53.2) (65,54.2)
  (70,55.8) (75,51.2) (80,50.9) (85,54.5) (90,52.3) (95,47.5) (99,50.3)
};

\legend{\textsc{ADAPT},FedAvg,Median}
\end{axis}

\begin{axis}[
    at={(plotB.east)}, anchor=west, xshift=0.5cm,
    width=0.31\textwidth, height=5.2cm,
    xlabel={Round index},
    xmin=0, xmax=100, ymin=0, ymax=75,
    xtick={0,20,40,60,80,100},
    ytick={0,10,20,30,40,50,60,70},
    yticklabels={},
    grid=major, grid style={gray!25},
    title={\small\textbf{(c) Multi-Regime}},
    title style={at={(0.5,1.02)}},
    thick,
]
\fill[red!5]  (axis cs:0,0)  rectangle (axis cs:25,75);
\fill[red!12] (axis cs:25,0) rectangle (axis cs:50,75);
\fill[red!22] (axis cs:50,0) rectangle (axis cs:75,75);
\fill[red!8]  (axis cs:75,0) rectangle (axis cs:100,75);
\draw[red!40, dashed] (axis cs:25,0) -- (axis cs:25,75);
\draw[red!40, dashed] (axis cs:50,0) -- (axis cs:50,75);
\draw[red!40, dashed] (axis cs:75,0) -- (axis cs:75,75);
\node[font=\tiny, red!60!black] at (axis cs:12.5,5) {$\rho{=}0.1$};
\node[font=\tiny, red!60!black] at (axis cs:37.5,5) {$\rho{=}0.3$};
\node[font=\tiny, red!60!black] at (axis cs:62.5,5) {$\rho{=}0.5$};
\node[font=\tiny, red!60!black] at (axis cs:87.5,5) {$\rho{=}0.2$};

\addplot[blue!80!black, thick, mark=none] coordinates {
  (0,10.0) (5,23.2) (10,33.8) (15,45.0) (20,47.7) (25,51.6)
  (30,53.9) (35,51.7) (40,56.1) (45,59.9) (50,61.3)
  (55,57.7) (60,55.6) (65,64.6) (70,61.9) (75,65.2)
  (80,64.3) (85,65.9) (90,67.0) (95,67.5) (99,67.8)
};

\addplot[red!70!black, thick, mark=none, densely dashed] coordinates {
  (0,10.1) (5,26.8) (10,40.1) (15,43.5) (20,46.5) (25,49.3)
  (30,51.1) (35,51.0) (40,53.7) (45,50.7) (50,54.9)
  (55,50.7) (60,57.1) (65,53.9) (70,54.9) (75,51.1)
  (80,55.0) (85,60.6) (90,60.4) (95,58.2) (99,61.3)
};

\addplot[green!50!black, thick, mark=none, densely dotted] coordinates {
  (0,10.0) (5,18.9) (10,25.0) (15,31.8) (20,40.8) (25,46.9)
  (30,43.2) (35,46.0) (40,46.4) (45,47.2) (50,47.5)
  (55,44.9) (60,48.8) (65,49.1) (70,50.5) (75,50.3)
  (80,49.7) (85,54.0) (90,54.1) (95,53.7) (99,56.5)
};

\end{axis}
\end{tikzpicture}
\caption{\textbf{CIFAR-10 evaluation accuracy under three non-stationary Byzantine
schedules} (Dirichlet $\alpha=0.5$, $T=100$, sign-flip).
Straight segments connect selected, rounded three-seed means at
plot indices 0--99. Shading indicates the target fraction. Dashed
vertical lines mark the boundaries in (a)~Clean Surge and (c)~Multi-Regime.
Panel (b) shows Gradual Infiltration. Table~\ref{tab:temporal_summary}
reports the final results for all five methods, including FLTrust and Krum.}
\label{fig:temporal}
\end{figure*}
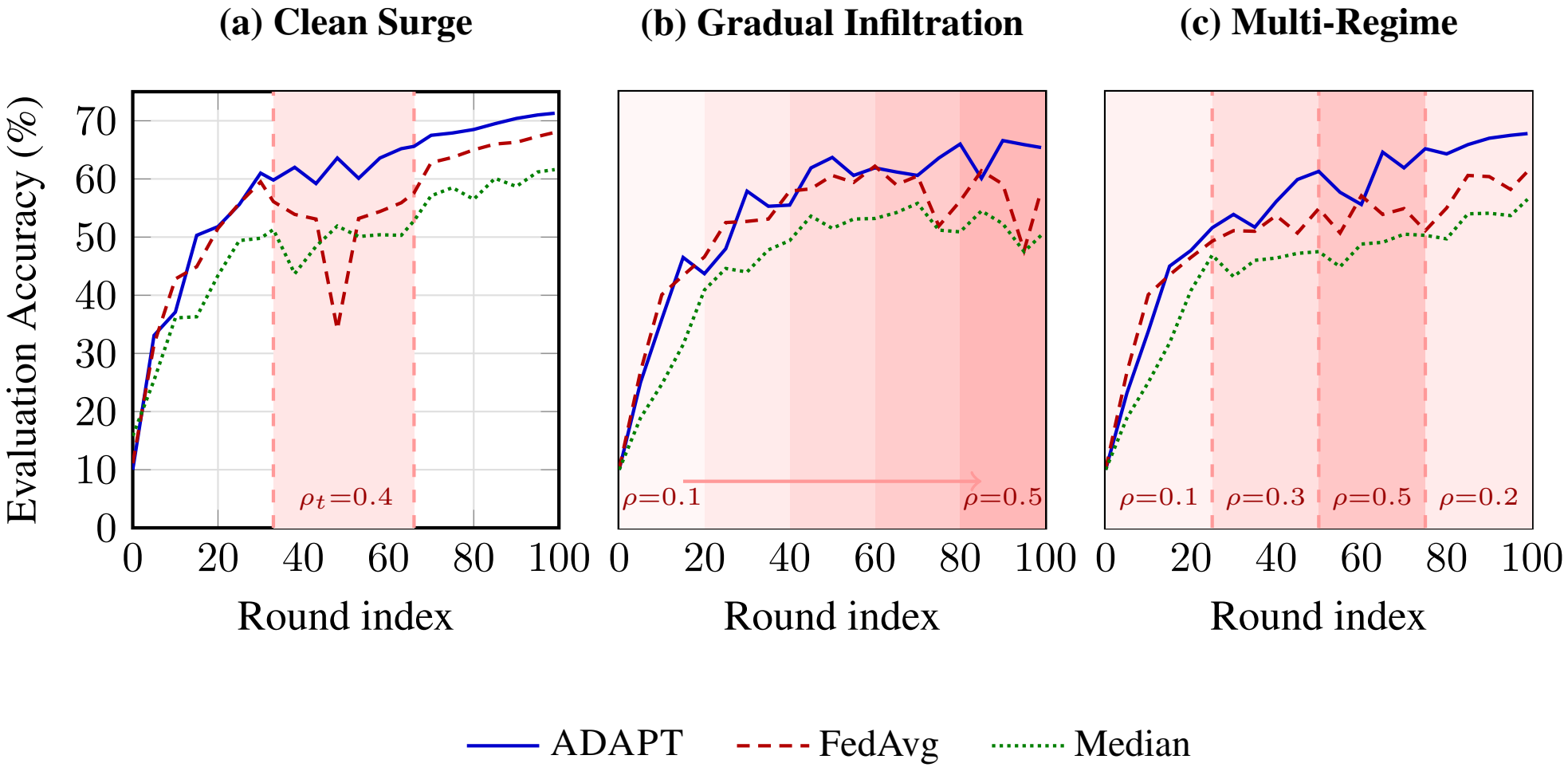

Table~\ref{tab:temporal_summary} compares mean final accuracy by
target schedule. The differences are descriptive because the
available summaries do not establish whether the reported runs
used the common activation rule in Section~\ref{sec:exp:protocol}.

\begin{table}[t]
\centering
\caption{Reported final accuracy (\%) on CIFAR-10 by target attack
schedule (sign-flip, $T=100$, mean $\pm$ standard deviation over
three seeds). Section~\ref{sec:exp:protocol} describes reference
overlap and attacker activation. \textbf{Bold} marks the highest mean.}
\vspace{0.5em}
\label{tab:temporal_summary}
\small
\setlength{\tabcolsep}{2pt}
\begin{tabular}{lccc}
\toprule
& \textbf{Clean Surge} & \textbf{Gradual} & \textbf{Multi-Regime} \\
& \textbf{(S1)} & \textbf{(S2)} & \textbf{(S3)} \\
\midrule
\textsc{ADAPT}  & $\mathbf{71.28{\pm}0.74}$ & $\mathbf{65.36{\pm}1.14}$ & $\mathbf{67.84{\pm}0.96}$ \\
FLTrust         & $68.52{\pm}0.73$ & $60.14{\pm}1.31$ & $62.83{\pm}1.08$ \\
Krum            & $63.21{\pm}1.24$ & $52.78{\pm}1.52$ & $58.14{\pm}1.35$ \\
FedAvg          & $67.97{\pm}0.91$ & $57.99{\pm}1.42$ & $61.27{\pm}1.18$ \\
Median          & $61.59{\pm}1.05$ & $50.35{\pm}1.63$ & $56.46{\pm}1.27$ \\
\midrule
\makecell[l]{\textsc{ADAPT} minus \\ FLTrust (pp)} & $+2.76$ & $+5.22$ & $+5.01$ \\
\bottomrule
\end{tabular}
\end{table}

\textbf{Clean Surge (S1).}
During the surge, the lowest plotted accuracy for ADAPT-R is 59.2\%
at index~43. FedAvg reaches 34.1\% at index~48
(Fig.~\ref{fig:temporal}a). Both points precede the first eligible
alarm. ADAPT-R's mean final accuracy is 71.28\%, 2.76~pp above FLTrust.

\textbf{Gradual Infiltration (S2).}
Mean final accuracy is 65.36\% for ADAPT-R and 60.14\% for FLTrust.
The difference of 5.22~pp is the largest across the three schedules
(Fig.~\ref{fig:temporal}b). Reputation updates and scheduled
re-clustering begin before the first eligible detection test.

\textbf{Multi-Regime (S3).}
Mean final accuracy is 67.84\% for ADAPT-R and 62.83\% for FLTrust.
The difference is larger in both schedules that end under
attack (S2 and S3) than in S1, which ends with a clean regime.

\subsection{Sensitivity to the Amount of Reference Data (RQ2)}
\label{sec:exp:sensitivity}

\begin{figure}[b]
\centering
\begin{tikzpicture}
\begin{axis}[
    width=0.85\columnwidth, height=5cm,
    xlabel={Nominal reference set size $|D_0|$},
    ylabel={Evaluation Accuracy (\%)},
    xmin=500, xmax=11000,
    ymin=60, ymax=75,
    xtick={1000, 2500, 5000, 7500, 10000},
    xticklabels={1K, 2.5K, 5K, 7.5K, 10K},
    scaled x ticks=false,
    ytick={60,62,64,66,68,70,72,74},
    grid=major, grid style={gray!25},
    thick,
    mark options={solid, scale=1.2},
]
\addplot[blue!80!black, thick, mark=square*] coordinates {
  (1000, 69.95) (2500, 69.86) (5000, 69.03) (7500, 68.87) (10000, 69.76)
};

\addplot[red!70!black, densely dashed, thick, mark=none] coordinates {
  (500, 67.97) (11000, 67.97)
};
\node[font=\tiny, red!60!black, anchor=west] at (axis cs:7600,67.2) {FedAvg};

\end{axis}
\end{tikzpicture}
\caption{Clean Surge (sign-flip). Final \textsc{ADAPT} accuracy by
nominal reference-set size (one seed per point). The dashed line
shows the three-seed FedAvg mean.}
\label{fig:sensitivity}
\end{figure}
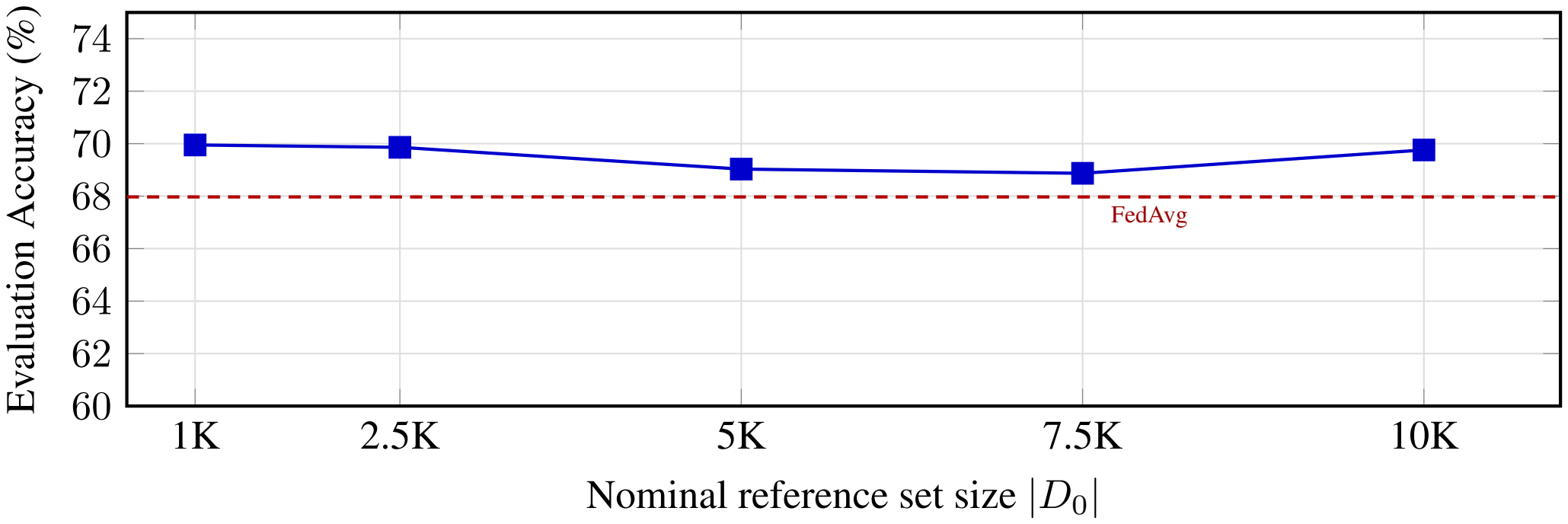

Across the five nominal sizes, final accuracy ranges from
68.87\% (7{,}500 examples) to 69.95\% (1{,}000 examples), a spread
of 1.08~pp with no monotone trend (Fig.~\ref{fig:sensitivity}).
The reference implementation computes the mean gradient over all
$|D_0|$ sampled examples, including those in a partial final batch.

\subsection{Handwritten Character Classification}
\label{sec:exp:femnist}

We compare the five methods on the 62-class character task under
Clean Surge ($N=100$, $\alpha=0.5$, $T=100$, sign-flip,
$r_t:0\to0.4\to0$).

\begin{table}[t]
\centering
\caption{Clean Surge on 62-class handwritten characters ($T=100$,
sign-flip). Entries are point estimates of accuracy (\%).
\textbf{Bold} marks the highest value in each column.}
\vspace{0.5em}
\label{tab:femnist}
\small
\begin{tabular}{lcc}
\toprule
\textbf{Method} & \textbf{Final Acc.} & \textbf{Best Acc.} \\
\midrule
\textsc{ADAPT}     & \textbf{86.27} & \textbf{86.81} \\
FLTrust            & 84.91          & 85.63 \\
Krum               & 79.45          & 81.38 \\
FedAvg             & 83.54          & 85.22 \\
Median             & 80.91          & 83.17 \\
\bottomrule
\end{tabular}
\end{table}

ADAPT-R reaches 86.27\% final accuracy, 1.36~pp above FLTrust and
6.82~pp above Krum (Table~\ref{tab:femnist}). Its reported minimum
during the attack interval is 82.8\%.

\subsection{Ablation Study (RQ3)}
\label{sec:exp:ablation}

\begin{table}[t]
\centering
\caption{CIFAR-10 ablation (sign-flip, mean $\pm$ std over 3~seeds).
$\Delta$ is the change relative to the full system.}
\label{tab:ablation}
\vspace{0.5em}
\small
\setlength{\tabcolsep}{1pt}
\begin{tabular}{lcccc}
\toprule
& \multicolumn{2}{c}{\textbf{Clean Surge (S1)}} & \multicolumn{2}{c}{\textbf{Multi-Regime (S3)}} \\
\cmidrule(lr){2-3}\cmidrule(lr){4-5}
\textbf{Variant} & \textbf{Acc.\ (\%)} & \textbf{$\Delta$} & \textbf{Acc.\ (\%)} & \textbf{$\Delta$} \\
\midrule
\textsc{ADAPT} (full)        & $\mathbf{71.28{\pm}0.74}$ & -- & $\mathbf{67.84{\pm}0.96}$ & -- \\
w/o clustering ($k_t{=}1$)   & $70.54{\pm}0.81$ & $-0.74$ & $66.92{\pm}1.04$ & $-0.92$ \\
w/o change detection         & $69.32{\pm}0.93$ & $-1.96$ & $63.94{\pm}1.23$ & $-3.90$ \\
Fixed $k_t{=}3$              & $70.71{\pm}0.78$ & $-0.57$ & $67.03{\pm}0.98$ & $-0.81$ \\
Static $\hat{\rho}{=}0.2$    & $70.42{\pm}0.85$ & $-0.86$ & $66.47{\pm}1.12$ & $-1.37$ \\
\bottomrule
\end{tabular}
\end{table}

The largest mean decreases in Table~\ref{tab:ablation} occur when
detection is disabled (1.96~pp in S1 and 3.90~pp in S3). This ablation
removes selective restart, alarm-triggered re-clustering and the
temporary discount change while retaining scheduled re-clustering.
In S3 the first eligible test follows the boundaries at rounds 25
and 50 and precedes the boundary at round 75.

Fixing $\hat\rho=0.2$ changes both the allocation rule and the
alarm-time choice of $k$. At $N=100$, Eq.~\eqref{eq:granularity_100}
keeps $k=10$ whenever $\hat\rho\le0.4$, while
Eq.~\eqref{eq:quota_seed} can still change the eligible clusters.
The 0.86~pp (S1) and 1.37~pp (S3) decreases for the fixed index could
thus reflect changes in allocation even at constant granularity. The smaller
S1 differences are comparable to the reported seed standard deviations.

\subsection{Robustness Across Attack Families (RQ4)}
\label{sec:exp:adaptive}

We express all four attacks in the global-minus-local convention.
The reference implementation applies the same perturbation rule
to every method for a given attack.

\noindent\textit{Sign-flip~\cite{fang2020local}:}
$g_i \leftarrow -g_i$.

\noindent\textit{Boosted noisy negation~\cite{fang2020local}:}
$g_{\mathrm{byz}}=-\beta\,g_{\mathrm{honest}}+\boldsymbol{\epsilon}$ with
$\beta=3$, where the coordinates of $\boldsymbol{\epsilon}$ are i.i.d.\
$\mathcal{N}(0,(0.01\|g_{\mathrm{honest}}\|)^2)$. For our
$d\approx7.5\times10^5$-parameter model,
$\|\boldsymbol{\epsilon}\|\approx0.01\sqrt d\,\|g_{\mathrm{honest}}\|\approx8.7\|g_{\mathrm{honest}}\|$.
The noise norm therefore typically exceeds the norm of the negated
component, $3\|g_{\mathrm{honest}}\|$. This attack perturbs both
magnitude and direction.

\noindent\textit{Cosine-preserving:}
the attacker mixes a public proxy direction $\hat g_{\mathrm{proxy}}$ (the
previous global update) with an orthogonal malicious component,
$g_{\mathrm{byz}}=\|g\|(\cos\vartheta\,\hat g_{\mathrm{proxy}}+\sin\vartheta\,\hat g_{\perp})$
with $\cos\vartheta=0.7$. The prescribed cosine is relative to the
previous global update. In the reference implementation,
$\hat g_{\perp}$ is the normalized projection of $-g$ onto the
orthogonal complement of the proxy. For a degenerate projection,
the implementation projects the coordinate vector least aligned with
the proxy. If the proxy is unavailable or zero, it uses sign-flip.
Alignment with the private reference can differ from the prescribed
cosine, and sufficiently high alignment can violate
Assumption~\ref{assump:margin}.

\noindent\textit{Backdoor~\cite{gu2017badnets,bagdasaryan2020backdoor}:}
the attacker blends its honest update with a final-layer trigger delta toward
class $c^*=0$,
$g_{\mathrm{byz}}=(1-a)\,g_{\mathrm{honest}}+a\,g_{\mathrm{trigger}}$, with
$a=0.5$ and a trigger boost of $3$. In the CIFAR-10 reference
implementation, let $G_c$ be row $c$ of the honest final-layer weight
difference and $u_c$ its mean absolute entry. The trigger row has
constant entries $-3u_0$ for class~0 and $0.3u_c$ for each other
class. The trigger bias is $-1.5$ for class~0 and zero otherwise.
These signs follow the global-minus-local convention. The blend
applies only to the final layer. The reported reference cosine of
approximately $0.06$ corresponds to $s\approx0.53$.

\begin{table}[t!]
\centering
\caption{Final CIFAR-10 accuracy (\%) under Clean Surge ($T{=}100$) for four
attack families (mean $\pm$ std over 3 seeds; reference-overlap protocol). \textbf{Bold} marks the best.}
\label{tab:adaptive}
\setlength{\tabcolsep}{1pt}
\footnotesize
\begin{tabular}{lcccc}
\toprule
\textbf{Method} & \textbf{Sign-flip} & \textbf{Noisy neg.} & \textbf{Cos.-pres.} & \textbf{Backdoor} \\
\midrule
\textsc{ADAPT}  & $\mathbf{71.28\pm0.74}$ & $\mathbf{65.22\pm0.95}$ & $\mathbf{69.65\pm0.71}$ & $\mathbf{70.28\pm0.68}$ \\
FLTrust         & $68.52\pm0.73$ & $64.18\pm0.88$ & $68.91\pm0.79$ & $69.72\pm0.74$ \\
Krum            & $63.21\pm1.24$ & $57.35\pm1.41$ & $64.54\pm1.15$ & $65.88\pm1.19$ \\
FedAvg          & $67.97\pm0.91$ & $10.01\pm0.02$ & $69.27\pm0.83$ & $69.40\pm0.79$ \\
Median          & $61.59\pm1.05$ & $62.43\pm1.18$ & $64.11\pm1.12$ & $64.07\pm1.08$ \\
\bottomrule
\end{tabular}
\end{table}

\begin{table}[t!]
\centering
\caption{Backdoor attack success rate (ASR, \%) and main-task accuracy
(\%) under CIFAR-10 Clean Surge (mean $\pm$ std over 3 seeds).
Section~\ref{sec:exp:adaptive} distinguishes the two peak statistics
computed by the reference evaluator.}
\label{tab:asr}
\small
\setlength{\tabcolsep}{3pt}
\begin{tabular}{lccc}
\toprule
\textbf{Method} & \textbf{Accuracy} & \textbf{Peak ASR} & \textbf{Final ASR} \\
\midrule
\textsc{ADAPT}  & $\mathbf{70.28{\pm}0.68}$ & $\mathbf{14.6{\pm}2.8}$ & $\mathbf{3.2{\pm}1.1}$ \\
FLTrust         & $69.72{\pm}0.74$ & $19.8{\pm}3.5$ & $7.4{\pm}1.9$ \\
Krum            & $65.88{\pm}1.19$ & $37.1{\pm}4.7$ & $14.6{\pm}3.2$ \\
FedAvg          & $69.40{\pm}0.79$ & $68.4{\pm}7.2$ & $21.3{\pm}4.1$ \\
Median          & $64.07{\pm}1.08$ & $31.5{\pm}5.1$ & $11.2{\pm}2.6$ \\
\bottomrule
\end{tabular}
\end{table}

\textbf{Accuracy.}
ADAPT-R has the highest mean final accuracy across the four attacks,
ranging from 65.22\% to 71.28\% (Table~\ref{tab:adaptive}). Under
boosted noisy negation, FedAvg finishes at 10.01\% and ADAPT-R at
65.22\%. Reference normalization removes the inflated norm, while
the alignment factor depends on direction. Under the cosine-preserving
attack, FedAvg, FLTrust and ADAPT-R finish within 1~pp of one another.
The prescribed proxy cosine alone does not determine $\bar S_t$ in
Proposition~\ref{prop:descent}. Outside sign-flip, the margins over
FLTrust (0.56--1.04~pp) are comparable to the seed standard deviations.

\textbf{Backdoor success.}
ASR is the percentage of trigger-stamped evaluation inputs classified
as class~0. The reference evaluator sets a bottom-right square to
normalized intensity~1 in every channel. It records the side length,
whether true class-0 inputs are included, and the target hits and
denominator each round. Let $a_{r,t}$ denote the ASR for seed $r$
at round $t$. For $\mathcal I=\{34,\ldots,66\}$ it computes both
\[
 \max_{t\in\mathcal I}\frac{1}{3}\sum_{r=1}^3 a_{r,t}
 \;\le\;\frac{1}{3}\sum_{r=1}^3\max_{t\in\mathcal I} a_{r,t}.
\]
The left side takes the peak of the mean curve. The right side
averages the three seed-specific peaks. The reference evaluator
uses round~100 for final ASR. The summaries for Table~\ref{tab:asr}
do not specify the trigger pattern, the treatment of true class-0
inputs in the denominator or the order of peak aggregation.

Peak ASR is 14.6\% for ADAPT-R, 53.8~pp below FedAvg (68.4\%) and
5.2~pp below FLTrust. Final ASR is 3.2\% for ADAPT-R and 7.4\% for
FLTrust. At $s\approx0.53$, the alignment factor remains on the
linear branch of Eq.~\eqref{eq:asymmetric_penalty}.

\subsection{Computational Overhead}
\label{sec:exp:efficiency}

\begin{table}[t]
\centering
\caption{Wall-clock time per simulated round on one NVIDIA A100
with $N=100$ and $m=10$ (mean $\pm$ standard deviation over three trials).
Times include serialized client training. Percentages give the increase
relative to FedAvg. The server cost column lists the principal
computational terms, including amortized clustering where applicable.
$C_0$ denotes the cost of the reference gradient.}
\label{tab:efficiency}
\vspace{0.5em}
\small
\setlength{\tabcolsep}{3pt}
\begin{tabular}{lccc}
\toprule
\textbf{Method} & \textbf{Round (ms)} & \textbf{Increase} & \textbf{Server cost} \\
\midrule
FedAvg         & $3{,}959 \pm 66$ & n/a        & $O(md)$ \\
Median         & $4{,}099 \pm 99$ & $+3.5\%$  & $O(md\log m)$ \\
FLTrust        & $4{,}127 \pm 84$ & $+4.2\%$  & $O(md)+C_0$ \\
Krum           & $5{,}843 \pm 112$ & $+47.6\%$ & $O(m^2 d)$ \\
\textsc{ADAPT} & $4{,}508 \pm 71$ & $+13.9\%$ & \makecell{$O(md)+C_0$\\$+\,O(m(k_t{+}N/k_t))$\\+ amort.\ clust.} \\
\bottomrule
\end{tabular}
\end{table}

ADAPT-R's total simulated round takes 4{,}508\,ms versus 3{,}959\,ms for
FedAvg, a difference of 549\,ms or 13.9\%
(Table~\ref{tab:efficiency}). Relative to FLTrust, the difference is
381\,ms or 9.2\%. These timings include serialized local training on
one GPU with potentially different cohorts across methods.
Proposition~\ref{prop:complexity} gives the cost of ADAPT-M,
including fresh monitoring.

\subsection{Summary of Findings}
\label{sec:exp:summary}

ADAPT-R has the highest reported mean final accuracy in each
CIFAR-10 temporal schedule, 2.76--5.22~pp above FLTrust.
The differences are smaller for attacks other than sign-flip.
Disabling detection and the associated changes to selection yields
the largest decreases in the ablation study. Including local training,
a simulated ADAPT-R round takes 13.9\% longer than a FedAvg round.

\section{Discussion and Limitations}
\label{sec:discussion}

\subsection{Conditions for the Participation Bound}
ADAPT-M allows attackers to coordinate and adapt their updates within
a regime. Its detection guarantee requires sufficiently long regimes
and separated variance signatures. Limiting the number of changes in
the active set alone does not ensure separation. For example, an
identity swap that preserves the score multiset leaves every
permutation-invariant statistic of those scores unchanged.

Theorem~\ref{thm:direct_participation} permits changing honest rankings
because it compares ADAPT-M with its own distribution restricted to
honest clients. The proof requires a fixed honest set within each retained
prefix and a conditional score margin between every honest client and
every active attacker. The bound controls expected Byzantine selections.
The effect of a selected update on training also depends on its
aggregation weight and alignment with the population gradient.

\subsection{Reference Data and Signature Drift}
The reference gradient must produce informative scores for the margin and
signature assumptions to hold. Proposition~\ref{prop:descent} guarantees
descent of the population objective when the reference bias is below
the scaled alignment margin. Per-update scoring requires access to
individual updates. Secure aggregation protocols that reveal only
the sum of client updates preclude this scoring rule.

A decline in honest-score dispersion can mask the variance increase
associated with an attack. Proposition~\ref{prop:confinement} therefore
accounts for dispersion before and after a change. Conversely, gradual
drift can produce positive CUSUM increments. The delay bound requires
the stated drift and regime-length conditions.

\subsection{Feedback Cost and Empirical Scope}
Fresh uniform monitoring covers clients independently of their
selection probabilities at the request cost given in
Section~\ref{sec:complexity}. The score-feedback lower bound allows
the learner to use all cohort scores. When the cohort budget greatly
exceeds the monitoring budget, the rate comparison retains the factor
$\sqrt{b/m_{\mathrm{mon}}}$. This asymptotic comparison concerns score
regret under a query budget. It does not extend to arbitrary information
in the update vectors or to Byzantine participation.
Remark~\ref{rem:finite_horizon} quantifies the long horizons required
by the joint sufficient conditions.

The four baselines sample clients uniformly. The temporal
comparisons therefore cover both client selection and aggregation.
On CIFAR-10, both ADAPT-R and FLTrust draw reference examples from
the evaluation split. With at most one alarm in 100 rounds, the
ablations measure the effect of enabling the detector but cannot
establish recovery across repeated changes.

Implementation and empirical evaluation of ADAPT-M remain future work.

\section{Conclusion}
\label{sec:conclusion}

A selector that rarely queries a client can miss a change in that
client's behavior. ADAPT-R relies on cohort uploads and uses current
alignment scores to weight the updates it receives. Under the
CIFAR-10 reference-overlap protocol, ADAPT-R had the highest
reported mean final accuracy for each of the three target schedules.

ADAPT-M gives every client the same probability of being monitored,
regardless of its probability of selection for aggregation. Under
the stated separation and regime-length conditions, we bound detection
delay and switching score regret. A positive conditional score margin
also yields a bound on expected Byzantine participation even when
the highest-scoring honest client changes every round.

\bibliographystyle{plainnat}
\bibliography{references}

@article{adamskiy2016closer,
  author        = {Adamskiy, Dmitry and Koolen, Wouter M. and Chernov, Alexey and Vovk, Vladimir},
  title         = {{A Closer Look at Adaptive Regret}},
  journal       = {Journal of Machine Learning Research},
  volume        = {17},
  number        = {23},
  pages         = {1--21},
  year          = {2016},
  url           = {https://jmlr.org/papers/v17/13-533.html}
}

@inproceedings{auer2019adaptively,
  author        = {Auer, Peter and Gajane, Pratik and Ortner, Ronald},
  title         = {{Adaptively Tracking the Best Bandit Arm with an Unknown Number of Distribution Changes}},
  booktitle     = {Proceedings of the Thirty-Second Conference on Learning Theory},
  series        = {Proceedings of Machine Learning Research},
  volume        = {99},
  pages         = {138--158},
  publisher     = {PMLR},
  year          = {2019},
  url           = {https://proceedings.mlr.press/v99/auer19a.html}
}

@book{basseville1993detection,
  author        = {Basseville, Mich{\`{e}}le and Nikiforov, Igor V.},
  title         = {{Detection of Abrupt Changes: Theory and Application}},
  publisher     = {Prentice Hall},
  address       = {Englewood Cliffs, NJ},
  year          = {1993},
  isbn          = {9780131267800},
  url           = {https://web.mit.edu/fustflum/documents/papers/basseville.pdf}
}

@inproceedings{blanchard2017machine,
  author        = {Blanchard, Peva and {El Mhamdi}, El Mahdi and Guerraoui, Rachid and Stainer, Julien},
  title         = {{Machine Learning with Adversaries: Byzantine Tolerant Gradient Descent}},
  booktitle     = {Advances in Neural Information Processing Systems},
  volume        = {30},
  pages         = {119--129},
  publisher     = {Curran Associates, Inc.},
  year          = {2017},
  url           = {https://proceedings.neurips.cc/paper/2017/hash/f4b9ec30ad9f68f89b29639786cb62ef-Abstract.html}
}

@inproceedings{cao2020fltrust,
  author        = {Cao, Xiaoyu and Fang, Minghong and Liu, Jia and Gong, Neil Zhenqiang},
  title         = {{FLTrust: Byzantine-robust Federated Learning via Trust Bootstrapping}},
  booktitle     = {Proceedings 2021 Network and Distributed System Security Symposium},
  publisher     = {Internet Society},
  year          = {2021},
  doi           = {10.14722/ndss.2021.24434},
  url           = {https://doi.org/10.14722/ndss.2021.24434}
}

@inproceedings{cesa2013gang,
  author        = {Cesa-Bianchi, Nicol{\`{o}} and Gentile, Claudio and Zappella, Giovanni},
  title         = {{A Gang of Bandits}},
  booktitle     = {Advances in Neural Information Processing Systems},
  volume        = {26},
  pages         = {737--745},
  publisher     = {Curran Associates, Inc.},
  year          = {2013},
  url           = {https://proceedings.neurips.cc/paper/2013/hash/18997733ec258a9fcaf239cc55d53363-Abstract.html}
}

@article{deb2013evolutionary,
  author        = {Deb, Kalyanmoy and Jain, Himanshu},
  title         = {{An Evolutionary Many-Objective Optimization Algorithm Using Reference-Point-Based Nondominated
                  Sorting Approach, Part I: Solving Problems With Box Constraints}},
  journal       = {IEEE Transactions on Evolutionary Computation},
  volume        = {18},
  number        = {4},
  pages         = {577--601},
  year          = {2014},
  doi           = {10.1109/tevc.2013.2281535},
  url           = {https://doi.org/10.1109/tevc.2013.2281535}
}

@inproceedings{deressa2024trustbandit,
  author        = {Deressa, Biniyam and Hasan, M. Anwar},
  title         = {{{TrustBandit}: Optimizing Client Selection for Robust Federated Learning Against Poisoning Attacks}},
  booktitle     = {IEEE INFOCOM 2024 - IEEE Conference on Computer Communications Workshops (INFOCOM WKSHPS)},
  pages         = {1--8},
  publisher     = {IEEE},
  year          = {2024},
  doi           = {10.1109/infocomwkshps61880.2024.10620802},
  url           = {https://doi.org/10.1109/infocomwkshps61880.2024.10620802}
}

@inproceedings{fang2020local,
  author        = {Minghong Fang and Xiaoyu Cao and Jinyuan Jia and Neil Gong},
  title         = {{Local Model Poisoning Attacks to {Byzantine-Robust} Federated Learning}},
  booktitle     = {29th USENIX Security Symposium (USENIX Security 20)},
  pages         = {1605--1622},
  publisher     = {USENIX Association},
  year          = {2020},
  url           = {https://www.usenix.org/conference/usenixsecurity20/presentation/fang}
}

@inproceedings{garivier2008upper,
  author        = {Garivier, Aur{\'{e}}lien and Moulines, Eric},
  title         = {{On Upper-Confidence Bound Policies for Switching Bandit Problems}},
  booktitle     = {Algorithmic Learning Theory},
  series        = {Lecture Notes in Computer Science},
  volume        = {6925},
  pages         = {174--188},
  publisher     = {Springer},
  year          = {2011},
  doi           = {10.1007/978-3-642-24412-4_16},
  url           = {https://doi.org/10.1007/978-3-642-24412-4_16}
}

@inproceedings{ghosh2020efficient,
  author        = {Ghosh, Avishek and Chung, Jichan and Yin, Dong and Ramchandran, Kannan},
  title         = {{An Efficient Framework for Clustered Federated Learning}},
  booktitle     = {Advances in Neural Information Processing Systems},
  volume        = {33},
  pages         = {19586--19597},
  publisher     = {Curran Associates, Inc.},
  year          = {2020},
  url           = {https://proceedings.neurips.cc/paper/2020/hash/e32cc80bf07915058ce90722ee17bb71-Abstract.html}
}

@article{hard2018federated,
  author        = {Hard, Andrew and Rao, Kanishka and Mathews, Rajiv and Ramaswamy, Swaroop and Beaufays, Fran{\c{c}}oise and Augenstein, Sean and Eichner, Hubert and Kiddon, Chlo{\'{e}} and Ramage, Daniel},
  title         = {{Federated Learning for Mobile Keyboard Prediction}},
  journal       = {arXiv preprint arXiv:1811.03604},
  year          = {2018},
  eprint        = {1811.03604},
  archivePrefix = {arXiv},
  doi           = {10.48550/arXiv.1811.03604},
  url           = {https://arxiv.org/abs/1811.03604}
}

@article{hsu2019measuring,
  author        = {Hsu, Tzu-Ming Harry and Qi, Hang and Brown, Matthew},
  title         = {{Measuring the Effects of Non-Identical Data Distribution for Federated Visual Classification}},
  journal       = {arXiv preprint arXiv:1909.06335},
  year          = {2019},
  eprint        = {1909.06335},
  archivePrefix = {arXiv},
  doi           = {10.48550/arXiv.1909.06335},
  url           = {https://arxiv.org/abs/1909.06335}
}

@article{huang2023active,
  author        = {Huang, Honglan and Shi, Wei and Feng, Yanghe and Niu, Chaoyue and Cheng, Guangquan and Huang, Jincai and Liu, Zhong},
  title         = {{Active Client Selection for Clustered Federated Learning}},
  journal       = {IEEE Transactions on Neural Networks and Learning Systems},
  volume        = {35},
  number        = {11},
  pages         = {16424--16438},
  year          = {2024},
  doi           = {10.1109/tnnls.2023.3294295},
  url           = {https://doi.org/10.1109/tnnls.2023.3294295}
}

@article{kairouz2021advances,
  author        = {Kairouz, Peter and McMahan, H. Brendan and Avent, Brendan and Bellet, Aur{\'{e}}lien and Bennis,
                  Mehdi and Bhagoji, Arjun Nitin and Bonawitz, Kallista and Charles, Zachary and Cormode, Graham
                  and Cummings, Rachel and D'Oliveira, Rafael G. L. and Eichner, Hubert and {El Rouayheb}, Salim
                  and Evans, David and Gardner, Josh and Garrett, Zachary and Gasc{\'{o}}n, Adri{\`{a}} and Ghazi,
                  Badih and Gibbons, Phillip B. and Gruteser, Marco and Harchaoui, Zaid and He, Chaoyang and He,
                  Lie and Huo, Zhouyuan and Hutchinson, Ben and Hsu, Justin and Jaggi, Martin and Javidi, Tara and
                  Joshi, Gauri and Khodak, Mikhail and Kone{\v{c}}n{\'{y}}, Jakub and Korolova, Aleksandra and
                  Koushanfar, Farinaz and Koyejo, Sanmi and Lepoint, Tancr{\`{e}}de and Liu, Yang and Mittal,
                  Prateek and Mohri, Mehryar and Nock, Richard and {\"{O}}zg{\"{u}}r, Ayfer and Pagh, Rasmus and
                  Raykova, Mariana and Qi, Hang and Ramage, Daniel and Raskar, Ramesh and Song, Dawn and Song,
                  Weikang and Stich, Sebastian U. and Sun, Ziteng and Suresh, Ananda Theertha and Tram{\`{e}}r,
                  Florian and Vepakomma, Praneeth and Wang, Jianyu and Xiong, Li and Xu, Zheng and Yang, Qiang and
                  Yu, Felix X. and Yu, Han and Zhao, Sen},
  title         = {{Advances and Open Problems in Federated Learning}},
  journal       = {Foundations and Trends in Machine Learning},
  volume        = {14},
  number        = {1--2},
  pages         = {1--210},
  year          = {2021},
  doi           = {10.1561/2200000083},
  url           = {https://doi.org/10.1561/2200000083}
}

@misc{kocsis2006discounted,
  author        = {Kocsis, Levente and Szepesv{\'{a}}ri, Csaba},
  title         = {{Discounted UCB}},
  year          = {2006},
  howpublished  = {Presentation at the 2nd {PASCAL} Challenges Workshop, Venice, Italy},
  url           = {https://www.videolectures.net/events/pcw06_venice}
}

@inproceedings{lu2010contextual,
  author        = {Lu, Tyler and P{\'{a}}l, D{\'{a}}vid and P{\'{a}}l, Martin},
  title         = {{Contextual Multi-Armed Bandits}},
  booktitle     = {Proceedings of the Thirteenth International Conference on Artificial Intelligence and Statistics},
  series        = {Proceedings of Machine Learning Research},
  volume        = {9},
  pages         = {485--492},
  publisher     = {PMLR},
  year          = {2010},
  url           = {https://proceedings.mlr.press/v9/lu10a.html}
}

@inproceedings{mcmahan2017communication,
  author        = {McMahan, H. Brendan and Moore, Eider and Ramage, Daniel and Hampson, Seth and {Ag{\"{u}}era y
                  Arcas}, Blaise},
  title         = {{Communication-Efficient Learning of Deep Networks from Decentralized Data}},
  booktitle     = {Proceedings of the 20th International Conference on Artificial Intelligence and Statistics},
  series        = {Proceedings of Machine Learning Research},
  volume        = {54},
  pages         = {1273--1282},
  publisher     = {PMLR},
  year          = {2017},
  url           = {https://proceedings.mlr.press/v54/mcmahan17a.html}
}

@inproceedings{nguyen2022flame,
  author        = {Thien Duc Nguyen and Phillip Rieger and Huili Chen and Hossein Yalame and Helen M{\"{o}}llering and Hossein Fereidooni and Samuel Marchal and Markus Miettinen and Azalia Mirhoseini and Shaza Zeitouni and Farinaz Koushanfar and Ahmad-Reza Sadeghi and Thomas Schneider},
  title         = {{{FLAME}: Taming Backdoors in Federated Learning}},
  booktitle     = {31st USENIX Security Symposium (USENIX Security 22)},
  pages         = {1415--1432},
  publisher     = {USENIX Association},
  year          = {2022},
  url           = {https://www.usenix.org/conference/usenixsecurity22/presentation/nguyen}
}

@article{rieke2020future,
  author        = {Rieke, Nicola and Hancox, Jonny and Li, Wenqi and Milletar{\`{i}}, Fausto and Roth, Holger R. and Albarqouni, Shadi and Bakas, Spyridon and Galtier, Mathieu N. and Landman, Bennett A. and Maier-Hein, Klaus and Ourselin, S{\'{e}}bastien and Sheller, Micah and Summers, Ronald M. and Trask, Andrew and Xu, Daguang and Baust, Maximilian and Cardoso, M. Jorge},
  title         = {{The Future of Digital Health with Federated Learning}},
  journal       = {npj Digital Medicine},
  volume        = {3},
  number        = {1},
  pages         = {119},
  year          = {2020},
  doi           = {10.1038/s41746-020-00323-1},
  url           = {https://doi.org/10.1038/s41746-020-00323-1}
}

@article{sattler2020clustered,
  author        = {Sattler, Felix and M{\"u}ller, Klaus-Robert and Samek, Wojciech},
  title         = {{Clustered Federated Learning: Model-Agnostic Distributed Multitask Optimization Under Privacy
                  Constraints}},
  journal       = {IEEE Transactions on Neural Networks and Learning Systems},
  volume        = {32},
  number        = {8},
  pages         = {3710--3722},
  year          = {2021},
  doi           = {10.1109/tnnls.2020.3015958},
  url           = {https://doi.org/10.1109/tnnls.2020.3015958}
}

@inproceedings{shejwalkar2021manipulating,
  author        = {Shejwalkar, Virat and Houmansadr, Amir},
  title         = {{Manipulating the Byzantine: Optimizing Model Poisoning Attacks and
                  Defenses for Federated Learning}},
  booktitle     = {Proceedings 2021 Network and Distributed System Security Symposium},
  publisher     = {Internet Society},
  year          = {2021},
  doi           = {10.14722/ndss.2021.24498},
  url           = {https://doi.org/10.14722/ndss.2021.24498}
}

@book{tartakovsky2014sequential,
  author        = {Tartakovsky, Alexander and Nikiforov, Igor and Basseville, Michele},
  title         = {{Sequential Analysis: Hypothesis Testing and Changepoint Detection}},
  publisher     = {Chapman and Hall/CRC},
  isbn          = {9780429152344},
  year          = {2014},
  doi           = {10.1201/b17279},
  url           = {https://doi.org/10.1201/b17279}
}

@inproceedings{wan2022shielding,
  author        = {Wan, Wei and Hu, Shengshan and Lu, Jianrong and Zhang, Leo Yu and Jin, Hai and He, Yuanyuan},
  title         = {{Shielding Federated Learning: Robust Aggregation with Adaptive Client
                  Selection}},
  booktitle     = {Proceedings of the Thirty-First International Joint Conference on Artificial Intelligence},
  pages         = {753--760},
  publisher     = {International Joint Conferences on Artificial Intelligence Organization},
  year          = {2022},
  doi           = {10.24963/ijcai.2022/106},
  url           = {https://doi.org/10.24963/ijcai.2022/106}
}

@inproceedings{yin2018byzantine,
  author        = {Yin, Dong and Chen, Yudong and Ramchandran, Kannan and Bartlett, Peter},
  title         = {{{B}yzantine-Robust Distributed Learning: Towards Optimal Statistical Rates}},
  booktitle     = {Proceedings of the 35th International Conference on Machine Learning},
  series        = {Proceedings of Machine Learning Research},
  volume        = {80},
  pages         = {5650--5659},
  publisher     = {PMLR},
  year          = {2018},
  url           = {https://proceedings.mlr.press/v80/yin18a.html}
}

@inproceedings{zhang2022fldetector,
  author        = {Zhang, Zaixi and Cao, Xiaoyu and Jia, Jinyuan and Gong, Neil Zhenqiang},
  title         = {{FLDetector: Defending Federated Learning Against Model Poisoning Attacks
                  via Detecting Malicious Clients}},
  booktitle     = {Proceedings of the 28th ACM SIGKDD Conference on Knowledge Discovery and Data Mining},
  pages         = {2545--2555},
  publisher     = {ACM},
  year          = {2022},
  doi           = {10.1145/3534678.3539231},
  url           = {https://doi.org/10.1145/3534678.3539231}
}

@article{gu2017badnets,
  author        = {Gu, Tianyu and Dolan-Gavitt, Brendan and Garg, Siddharth},
  title         = {{BadNets: Identifying Vulnerabilities in the Machine Learning Model Supply Chain}},
  journal       = {arXiv preprint arXiv:1708.06733},
  year          = {2017},
  eprint        = {1708.06733},
  archivePrefix = {arXiv},
  doi           = {10.48550/arXiv.1708.06733},
  url           = {https://arxiv.org/abs/1708.06733}
}

@inproceedings{bagdasaryan2020backdoor,
  author        = {Bagdasaryan, Eugene and Veit, Andreas and Hua, Yiqing and Estrin, Deborah and Shmatikov, Vitaly},
  title         = {{How To Backdoor Federated Learning}},
  booktitle     = {Proceedings of the Twenty Third International Conference on Artificial Intelligence and Statistics},
  series        = {Proceedings of Machine Learning Research},
  volume        = {108},
  pages         = {2938--2948},
  publisher     = {PMLR},
  year          = {2020},
  url           = {https://proceedings.mlr.press/v108/bagdasaryan20a.html}
}

@article{auer2002nonstochastic,
  author        = {Auer, Peter and Cesa-Bianchi, Nicol{\`{o}} and Freund, Yoav and Schapire, Robert E.},
  title         = {{The Nonstochastic Multiarmed Bandit Problem}},
  journal       = {SIAM Journal on Computing},
  volume        = {32},
  number        = {1},
  pages         = {48--77},
  year          = {2002},
  doi           = {10.1137/s0097539701398375},
  url           = {https://doi.org/10.1137/s0097539701398375}
}

@inproceedings{seldin2014prediction,
  author        = {Seldin, Yevgeny and Bartlett, Peter and Crammer, Koby and Abbasi-Yadkori, Yasin},
  title         = {{Prediction with Limited Advice and Multiarmed Bandits with Paid Observations}},
  booktitle     = {Proceedings of the 31st International Conference on Machine Learning},
  series        = {Proceedings of Machine Learning Research},
  volume        = {32},
  note          = {Cycle 1},
  pages         = {280--287},
  publisher     = {PMLR},
  year          = {2014},
  url           = {https://proceedings.mlr.press/v32/seldin14.html}
}

@article{lai1998information,
  author        = {Lai, Tze Leung},
  title         = {{Information Bounds and Quick Detection of Parameter Changes in Stochastic Systems}},
  journal       = {IEEE Transactions on Information Theory},
  volume        = {44},
  number        = {7},
  pages         = {2917--2929},
  year          = {1998},
  doi           = {10.1109/18.737522},
  url           = {https://doi.org/10.1109/18.737522}
}

@article{lorden1971procedures,
  author        = {Lorden, G.},
  title         = {{Procedures for Reacting to a Change in Distribution}},
  journal       = {The Annals of Mathematical Statistics},
  volume        = {42},
  number        = {6},
  pages         = {1897--1908},
  year          = {1971},
  doi           = {10.1214/aoms/1177693055},
  url           = {https://doi.org/10.1214/aoms/1177693055}
}

@article{liu2018change,
  author        = {Liu, Fang and Lee, Joohyun and Shroff, Ness},
  title         = {{A Change-Detection Based Framework for Piecewise-Stationary Multi-Armed Bandit Problem}},
  journal       = {Proceedings of the AAAI Conference on Artificial Intelligence},
  volume        = {32},
  number        = {1},
  pages         = {3651--3658},
  year          = {2018},
  doi           = {10.1609/aaai.v32i1.11746},
  url           = {https://doi.org/10.1609/aaai.v32i1.11746}
}

@inproceedings{cao2019nearly,
  author        = {Cao, Yang and Wen, Zheng and Kveton, Branislav and Xie, Yao},
  title         = {{Nearly Optimal Adaptive Procedure with Change Detection for Piecewise-Stationary Bandit}},
  booktitle     = {Proceedings of the Twenty-Second International Conference on Artificial Intelligence and Statistics},
  series        = {Proceedings of Machine Learning Research},
  volume        = {89},
  pages         = {418--427},
  publisher     = {PMLR},
  year          = {2019},
  url           = {https://proceedings.mlr.press/v89/cao19a.html}
}

@article{besson2022efficient,
  author        = {Lilian Besson and Emilie Kaufmann and Odalric-Ambrym Maillard and Julien Seznec},
  title         = {{Efficient Change-Point Detection for Tackling Piecewise-Stationary Bandits}},
  journal       = {Journal of Machine Learning Research},
  volume        = {23},
  number        = {77},
  pages         = {1--40},
  year          = {2022},
  url           = {https://jmlr.org/papers/v23/20-1384.html}
}

@article{long2023multi,
  author        = {Long, Guodong and Xie, Ming and Shen, Tao and Zhou, Tianyi and Wang, Xianzhi and Jiang, Jing},
  title         = {{Multi-Center Federated Learning: Clients Clustering for Better Personalization}},
  journal       = {World Wide Web},
  volume        = {26},
  number        = {1},
  pages         = {481--500},
  year          = {2023},
  doi           = {10.1007/s11280-022-01046-x},
  url           = {https://doi.org/10.1007/s11280-022-01046-x}
}

@article{li2026flex,
  author        = {Li, Mao and Li, Hao and Lin, Weiwei and Li, Dongdong and Zhang, Li and Wang, James Z.},
  title         = {{{FLEX}: Robust Client Selection for Dynamic Federated Learning Environments}},
  journal       = {Knowledge-Based Systems},
  volume        = {344},
  pages         = {116014},
  year          = {2026},
  doi           = {10.1016/j.knosys.2026.116014},
  url           = {https://doi.org/10.1016/j.knosys.2026.116014}
}

@article{wen2026rethinking,
  author        = {Wen, Wen and Xu, Guangquan and Zhu, Zehan and Dong, Wenyu and Xu, Jinming and Guo, Qi and Zhang,
                  Zhilu and Bai, Hongpeng and Long, Weifan},
  title         = {{Rethinking {Byzantine} Robustness in Dynamic Federated Learning: Participation-Aware Threats
                  and a Dynamic-Aware Defense}},
  journal       = {IEEE Transactions on Dependable and Secure Computing},
  pages         = {1--16},
  year          = {2026},
  doi           = {10.1109/tdsc.2026.3720267},
  url           = {https://doi.org/10.1109/tdsc.2026.3720267}
}

@article{tian2026dynamic,
  author        = {Tian, Haibao and He, Qiyong and Qu, Zhihai and Li, Xiuxian},
  title         = {{Dynamic Regret for {Byzantine}-Robust Online Federated Learning}},
  journal       = {IEEE Transactions on Signal Processing},
  volume        = {74},
  pages         = {1357--1367},
  year          = {2026},
  doi           = {10.1109/tsp.2026.3673260},
  url           = {https://doi.org/10.1109/tsp.2026.3673260}
}

\end{document}